\documentclass[10pt,twocolumn,letterpaper]{article}
\usepackage[width=6.875in,height=8.875in,top=0.85in,columnsep=0.3125in]{geometry}
\usepackage{times,graphicx,amsmath,amssymb,booktabs}
\usepackage[dvipsnames]{xcolor}
\usepackage[numbers,sort&compress]{natbib}
\usepackage[font=small,labelsep=period]{caption}
\usepackage[font=footnotesize,skip=3pt,subrefformat=parens]{subcaption}
\usepackage[hyphens]{url}
\usepackage[shortlabels,inline]{enumitem}
\setlist[itemize,enumerate]{noitemsep,leftmargin=*,topsep=0pt}
\usepackage{titlesec}
\titleformat{\section}{\large\bfseries}{\thesection}{.6em}{}
\titleformat{\subsection}{\normalsize\bfseries}{\thesubsection}{.6em}{}
\titlespacing*{\section}{0pt}{10pt plus 2pt minus 2pt}{5pt}
\titlespacing*{\subsection}{0pt}{8pt plus 2pt minus 2pt}{4pt}
\titlespacing*{\paragraph}{0pt}{6pt plus 1pt minus 1pt}{.6em}
\usepackage{cuted}
\usepackage{amsthm}

\usepackage{thmtools}

\usepackage{caption}
\usepackage{tikz}
\usetikzlibrary{arrows.meta}
\definecolor{figink}{HTML}{4A4A4A}

\usepackage{colortbl}
\usepackage{multirow}
\definecolor{tabfirst}{RGB}{146,197,222}
\definecolor{tabsecond}{RGB}{199,224,237}
\definecolor{tabthird}{RGB}{232,242,248}
\definecolor{tabgroup}{RGB}{240,240,240}
\definecolor{ink}{HTML}{000000}
\definecolor{inkmuted}{HTML}{8A8A8A}
\definecolor{gridc}{HTML}{E4E4E4}
\definecolor{bandc}{RGB}{240,240,240}  
\definecolor{ours}{HTML}{0072B2}
\definecolor{oursky}{HTML}{56B4E9}
\definecolor{vermillion}{HTML}{D55E00}
\definecolor{nanogs}{HTML}{D08A3A}
\definecolor{lightgaussian}{HTML}{8E6BBF}
\definecolor{refine}{HTML}{8A8A8A}
\definecolor{opacityc}{HTML}{9A9A9A}
\newcommand{\first}[1]{\cellcolor{tabfirst}\textbf{#1}}
\newcommand{\second}[1]{\cellcolor{tabsecond}#1}
\newcommand{\third}[1]{\cellcolor{tabthird}#1}
\newcommand{\tabgroup}[2]{\rowcolor{tabgroup}\multicolumn{#1}{@{}l}{\textit{#2}}\\}

\usepackage{microtype}

\usepackage{xspace}
\newcommand{\method}{SPARSE\xspace}
\newcommand{\ac}[1]{\textcolor{paperblue}{#1}}

\definecolor{paperblue}{HTML}{0072B2}
\usepackage[breaklinks,colorlinks,allcolors=paperblue]{hyperref}
\usepackage[capitalize]{cleveref}
\crefname{section}{Sec.}{Secs.}
\crefname{table}{Tab.}{Tabs.}
\hypersetup{pdftitle={SPARSE: Training-Free Splat Pruning And Merging with Ray and Spatial Error Bounds},pdfauthor={Luis Denninger, Dominik Muhle, Daniel Cremers}}
\renewcommand{\dbltopfraction}{0.95}
\renewcommand{\topfraction}{0.95}
\renewcommand{\textfraction}{0.03}
\newcommand{\maketitlesupplementary}{\twocolumn[{\centering\Large\bfseries SPARSE\\[4pt]Supplementary Material\par\vspace{1em}}]}
\title{\Large\bfseries \ac{SPARSE}: Training-Free \ac{S}plat \ac{P}runing \ac{A}nd Merging\\with \ac{R}ay and \ac{S}patial \ac{E}rror Bounds}
\author{Luis Denninger$^{1}$ \qquad Dominik Muhle$^{1}$ \qquad Daniel Cremers$^{1,2}$\\[4pt]
\small $^{1}$Technical University of Munich \qquad $^{2}$Munich Center for Machine Learning}
\date{}

\begin{document}
\maketitle
\begin{strip}
\centering
\includegraphics[width=\linewidth]{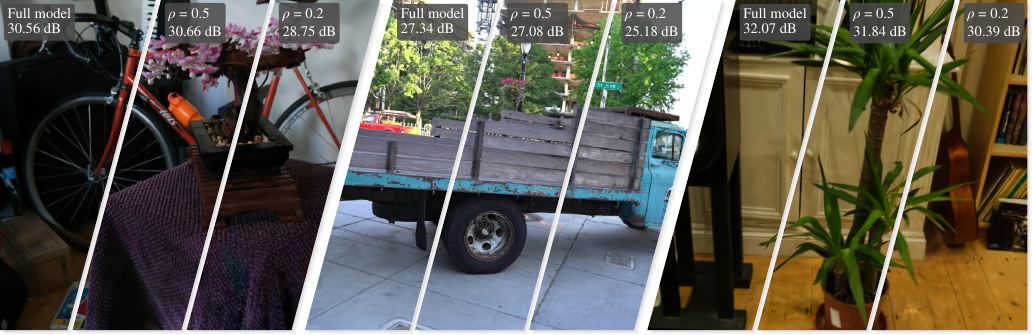}
\captionsetup{hypcap=false}
\captionof{figure}{\textbf{Training-free reduction at decreasing retention ratios.}
  Test views of \emph{bonsai}, \emph{truck}, and \emph{room}, split between the full model and \method at $\rho=0.5$ and $0.2$, without fine-tuning. Labels show full-view PSNR in dB.}
\captionsetup{hypcap=true}
\label{fig:teaser}%
\end{strip}

\begin{abstract}
Reducing a trained 3D Gaussian Splatting (3DGS) scene to a deployment budget requires two decisions: which primitives contribute little to the chosen views, and which visible neighbors can be represented together.
Pruning and merging address these two redundancies, but neither alone preserves quality across scenes at small budgets.
We relate both operations to rendering error through bounds on changes in the opacity and color fields.
A single removal changes each pixel channel by at most its blending weight.
For merging, moment matching minimizes the KL shape term of a spatial field bound.
These observations motivate \method, which first prunes low-contribution primitives to a count derived from blending-weight coverage, then merges neighboring survivors into moment-matched Gaussians.
Given a trained scene, target camera poses and intrinsics, and a primitive budget, \method produces a reduced scene without images or fine-tuning.
At $10\,\%$ of the original primitives on 3DGS-MCMC scenes, \method improves on the strongest training-free baseline for each dataset by 1.3, 1.1 and 1.6\,dB PSNR on Mip-NeRF 360, Tanks\&Temples and Deep Blending, respectively.
\par\noindent\mbox{\small The project page is available at \href{https://ldenninger.github.io/sparse-gs/}{ldenninger.github.io/sparse-gs/}.}
\end{abstract}

\section{Introduction}
\label{sec:intro}

3D Gaussian Splatting (3DGS)~\cite{kerbl2023} reconstructs a scene from images as millions of anisotropic Gaussian primitives and renders it in real time.
Memory and render time grow with the number of primitives, which therefore decides whether a scene can be stored, streamed, or rendered on a given device~\cite{bagdasarian2025zip}.

This number can be controlled either during training or after it.
Training-time methods can constrain the scene to a fixed budget during optimization~\cite{fang2024minisplatting,mallick2024taming,zhang2025gaussianspa}, using the captured images. Training at another fixed budget requires further optimization.
A trained scene, however, often outlives its images.
3DGS scenes are increasingly distributed as standalone 3D assets, detached from the images and cameras that produced them.
Their budget requirements are known only at deployment and vary across the devices and applications that display them.
Post-training reduction serves this case and complements training-time methods: it reduces any trained scene to a fraction $\rho$ of its primitives without images or retraining (\cref{fig:teaser}).

Existing post-training reduction methods either prune primitives that barely contribute to the image, such as faint or occluded ones~\cite{fan2024lightgaussian,hanson2025pup,chen2026refine}, or merge nearby primitives that represent the same surface~\cite{wang2025ghap,xiong2026nanogs}.
The two address different redundancies, and neither suffices alone: at $\rho = 0.1$, pruning trails merging by $3.6$\,dB on \emph{bicycle}, while merging trails pruning by $1.8$\,dB on \emph{train}.
Combining them requires preserving contributions that pruning alone would discard while removing primitives that need not participate in merging.

We study these complementary operations through the change they cause in the rendered image.
Measuring this change directly, however, requires re-rendering every view for every candidate, which is prohibitive for millions of primitives.
Cheaper linear approximations of the renderer hold only for small changes and therefore fail for merges, which move primitives far from their original positions.
We instead bound the per-ray rendering error of a removal or merge by the change it causes in the opacity and color fields.
The bounds connect blending weight to single-removal error and moment matching to the shape term of a merge bound, explaining the operators used in the two stages of \method.
A single removal changes a view by at most what the primitive paints in it, which turns the contribution scores of pruning methods into a bound on the rendering error.
\method thus first prunes the primitives that paint least in the views of interest, given by any set of camera poses.
For a given pair, moment matching minimizes the KL shape term of the merge bound.
\method then merges neighboring pairs in order of center distance without consulting any view.

At $\rho = 0.1$, \method improves on the strongest post-training baseline by $1.3$, $1.1$ and $1.6$\,dB on Mip-NeRF\,360~\cite{barron2022mipnerf360}, Tanks\&Temples~\cite{knapitsch2017tanks} and Deep Blending~\cite{hedman2018deepblending}, and can target the reduction to given camera poses.
In summary, our contributions are:
\begin{itemize}
\item rendering-error bounds that separate changes in opacity and
color fields, including a single-removal bound for fixed alpha
compositing and a spatial merge bound under stated assumptions.
The merge bound separates a KL shape term, minimized by moment
matching, from mass discrepancy.

\item \method, a training-free, two-stage reduction that prunes
by volume-weighted blending contribution in the target views
to a coverage-derived survivor count, then merges neighboring
survivors into moment-matched Gaussians in order of center
distance. The merge stage requires no cameras.

\item an empirical analysis of single-removal error and merge
ordering on real scenes, evaluating the removal bound and its
assumptions, and showing that scores from a linearized renderer
fail to rank the tested merges. We examine this failure in
relation to the displacement caused by merging.

\item experiments on three datasets showing improvements of
$1.3$, $1.1$, and $1.6$\,dB over the strongest evaluated
training-free baseline per dataset at $10\,\%$ retention on
3DGS-MCMC scenes. Across the evaluated retention ratios,
\method is the only evaluated method above the naive opacity pruning
on every dataset.
\end{itemize}

\section{Related Work}
\label{sec:related}

\newcommand{\ovpanel}[2]{\begin{tikzpicture}\node[inner sep=0] (img) {\includegraphics[width=\linewidth]{fig/overview/#1}};\node[anchor=north west, inner sep=1pt, font=\scriptsize] at (img.north west) {#2};\end{tikzpicture}}
\newcommand{\ovlemma}[3]{{\scriptsize\textbf{Lemma~#3}\enspace #2}\\[1pt]\includegraphics[width=\linewidth]{fig/overview/#1}}%
\begin{figure*}[t]
  \centering
  \begin{minipage}[t]{0.46\linewidth}
    \vspace{0pt}\centering
    \begin{minipage}[t]{0.497\linewidth}\vspace{0pt}\ovlemma{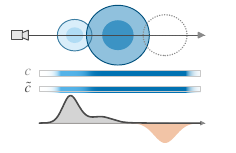}{ray transmittance}{1}\end{minipage}\hspace{-0.05in}%
    \begin{minipage}[t]{0.497\linewidth}\vspace{0pt}\ovlemma{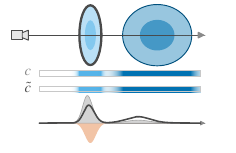}{ray color}{2}\end{minipage}\\[2pt]
    \begin{minipage}[t]{0.497\linewidth}\vspace{0pt}\ovlemma{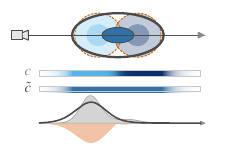}{recolored ray}{3}\end{minipage}\hspace{-0.05in}%
    \begin{minipage}[t]{0.497\linewidth}\vspace{0pt}\ovlemma{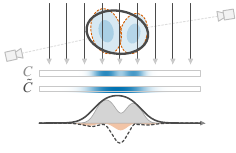}{parallel rays}{4}\end{minipage}\\[2pt]
    {\small (a) Error bounds along rays}
  \end{minipage}\hfill
  \begin{minipage}[t]{0.25\linewidth}
    \vspace{0pt}\centering
    \ovpanel{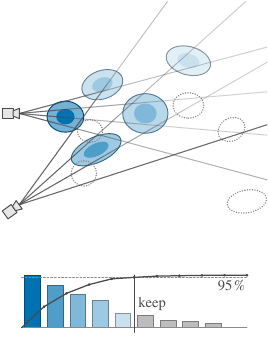}{}\\[2pt]
    {\small (b) Stage I: prune on the target rays}
  \end{minipage}\hfill
  \begin{minipage}[t]{0.25\linewidth}
    \vspace{0pt}\centering
    \begin{tikzpicture}\node[inner sep=0] (img) {\includegraphics[width=\linewidth]{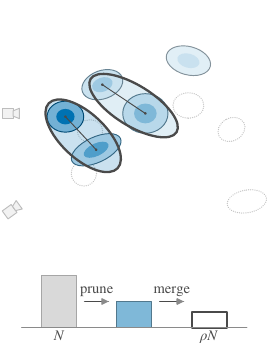}};\begin{pgfinterruptboundingbox}\draw[-{Triangle[length=3.5pt, width=3.5pt, round]}, line width=0.6pt, color=figink, line cap=round] ([xshift=-0.125in, yshift=0.45in]img.west) -- ([xshift=-0.012in, yshift=0.45in]img.west);\end{pgfinterruptboundingbox}\useasboundingbox (img.south west) rectangle (img.north east);\end{tikzpicture}\\[2pt]
    {\small (c) Stage II: merge pairs}
  \end{minipage}
  \caption{\textbf{Method overview.}
    (a) Ray colors before ($c$) and after ($\tilde c$) reduction, with blending weights $T\sigma$ below: original in gray, reduced in dark, and their difference in orange. The dashed curve shows the merge bound.
    (b) Pruning sets the survivor count from $95\,\%$ blending-weight coverage and a budget-dependent floor, then selects primitives by their volume-weighted scores. Removed primitives are dotted.
    (c) Merging replaces neighboring survivors (outlined), nearest centers first, until $\rho N$ remain.}
  \label{fig:overview}
\end{figure*}

\paragraph{Training-time reduction.}
Training-time methods control the number of primitives while the scene is optimized, through a fixed budget~\cite{mallick2024taming}, pruning by accumulated blending weight~\cite{fang2024minisplatting} or by a sensitivity score~\cite{hanson2025speedy}, a sparsity term~\cite{zhang2025gaussianspa}, or a learned mask~\cite{lee2024compact,zhang2024lp3dgs,liu2025maskgaussian}.
RadSplat~\cite{niemeyer2025radsplat} and Trimming the Fat~\cite{ali2024trimming} alternate pruning with fine-tuning, and MMGS~\cite{zhao2026mmgs} merges redundant Gaussians by optimal-transport aggregation during training.
Since the optimization compensates for every removed or merged primitive, these methods reach high fidelity at small budgets, but need the captured images. Training at another fixed budget requires further optimization.
\method targets the complementary setting of a trained scene whose images are unavailable and whose budget is set at deployment.

\paragraph{Post-training reduction.}
Post-training methods reduce a trained scene without retraining it and fall into two families that score candidates by different heuristics.
Pruning methods score each primitive by its contribution to the training views: LightGaussian~\cite{fan2024lightgaussian} by its blending weight summed over the training pixels and scaled by its volume, and PUP\,3D-GS~\cite{hanson2025pup} and REFINE~\cite{chen2026refine} by a second-order sensitivity of the rendered image.
These scores rank removals but do not bound the error they cause, and the full pipelines recover the lost quality by fine-tuning on the training images.
Camera-agnostic pruning~\cite{fasogbon2026camera} scores primitives by descriptors of their attributes, and MesonGS~\cite{xie2024mesongs} and FlexGaussian~\cite{tian2025flexgaussian} combine pruning with quantization, FlexGaussian with a budget set at deployment.
Merging methods read only the scene and borrow their costs from Gaussian mixture reduction~\cite{runnalls2007,zhang2023ctd}: GHAP~\cite{wang2025ghap} minimizes a squared Euclidean cost on means and covariances within KD-tree blocks and copies appearance from the nearest original primitive, and NanoGS~\cite{xiong2026nanogs} greedily merges neighboring pairs into their moment-matched Gaussian in order of a Monte Carlo estimate of the I-divergence plus a color term.
Our analysis connects blending weight to single-removal error and Gaussian mixture reduction to a spatial field bound (\cref{sec:lemma}).
\method shares its visibility score with LightGaussian and its moment-matched operator with NanoGS, but combines them through a blending-weight coverage rule and uses center distance for pair ordering.
The stage and ordering ablations separate the effects of these choices.

\paragraph{Rendering error as a criterion.}
Prior work obtains the image error of a candidate reduction in three ways.
Exact methods evaluate it by rendering: image-driven simplification~\cite{lindstrom2000image} re-renders a mesh for every edge collapse, and GaussianPOP~\cite{lee2026gaussianpop} derives the error of removing a Gaussian from the rendering equation and re-evaluates it iteratively as the scene changes.
Approximate methods expand the rendered image to second order, as PUP\,3D-GS and REFINE do through the Fisher information and an analytic Hessian, following Optimal Brain Damage~\cite{lecun1989obd,hassibi1992obs}. Such an expansion is cheap and predicts single removals, but we find that merges displace primitives beyond the range in which it holds (\cref{sec:lemma-exp}).
Level-of-detail methods optimize against the training images instead: Hierarchical 3DGS~\cite{kerbl2024hierarchical} and Octree-GS~\cite{ren2025octreegs} build a hierarchy of merged primitives or anchors and select a cut per viewpoint at render time, and CVT-GS~\cite{li2026cvtgs} trains a network that merges primitives under a rendering loss.
Our bounds avoid a local expansion of the renderer and do not require images or re-rendering for each candidate.
Their assumptions and the distinction between field error and rasterized image error are stated in \cref{sec:lemma}.

\section{Method}
\label{sec:method}

Given a trained scene of $N$ primitives, target cameras $\mathcal{V}$ with poses and intrinsics, and a retention ratio $\rho \in (0,1)$, \method seeks $M = \max(1,\operatorname{round}(\rho N))$ primitives whose renders from $\mathcal{V}$ match those of the original, and reaches this count in two stages (\cref{fig:overview}).
The rays through the pixels of $\mathcal{V}$ are the target rays, and since the reduction reads no image, $\mathcal{V}$ can be the training cameras or any other set of viewpoints.
\Cref{sec:setup} introduces the scene representation, \cref{sec:lemma} bounds the rendered error of a reduction ray by ray, and \cref{sec:prune,sec:merge} apply the two resulting rules as Stage I and Stage II.

\subsection{Scene Representation} %
\label{sec:setup}

A 3DGS scene with $N$ primitives defines the opacity field
\begin{align}
\sigma(x) &= \textstyle\sum_{i=1}^{N} \alpha_i\, g_i(x), \nonumber\\
g_i(x) &= \exp\!\big(-\tfrac{1}{2}(x-\mu_i)^\top \Sigma_i^{-1} (x-\mu_i)\big),
\label{eq:field}
\end{align}
with center $\mu_i \in \mathbb{R}^3$, covariance $\Sigma_i = R_i\,\mathrm{diag}(s_i)^2 R_i^\top$ given by a rotation $R_i$ and scales $s_i \in \mathbb{R}^3_{>0}$, opacity $\alpha_i \in (0,1)$, and spherical-harmonics (SH) coefficients $h_i$ that give the color $c_i$ in each viewing direction.
We write $\nu_i = s_{i,1}s_{i,2}s_{i,3}$ for the volume of a primitive and $m_i = \int \alpha_i g_i\,dx = (2\pi)^{3/2}\alpha_i \nu_i$ for its mass.
Rendering integrates this field along each ray $r(t)$, which accumulates the optical depth $A(t) = \int_0^t \sigma(r(s))\,ds$, has transmittance $T(t) = e^{-A(t)}$, and receives the color $C = \int_0^\infty T\,\sigma\,c\,dt$ from a color field $c(t) \in [0,1]$, analyzed per color channel.
3DGS evaluates this integral with a rasterizer that projects each primitive to a 2-D Gaussian $G_i$ and composites in depth order~\cite {kerbl2023}:
\begin{align}
C_p &= \textstyle\sum_i w_{p,i}\, c_i, \qquad w_{p,i} = a_{p,i}\, T_{p,i}, \nonumber\\
a_{p,i} &= \alpha_i\, G_i(p), \qquad T_{p,i} = \textstyle\prod_{j \prec i} \big(1 - a_{p,j}\big),
\label{eq:render}
\end{align}
where $j \prec i$ means that $j$ lies in front of $i$ and $T_{p,i}$ is the transmittance in front of $i$.
The blending weight $w_{p,i}$ is the fraction of pixel $p$ that primitive $i$ paints.
The standard rasterizer approximates the integral in three ways: the pixel opacity $\alpha_i G_i(p)$ of a projected, low-pass filtered Gaussian replaces $1 - \exp(-\int \alpha_i g_i\,dt)$~\cite{zwicker2002ewa}, primitives are sorted by center depth rather than per ray~\cite{radl2024stopthepop}, and the color varies with the viewing direction and may leave $[0,1]$.

\subsection{Per-ray error bounds}
\label{sec:lemma}

We price removals and merges by the change they cause in the rendered image, without rendering the reduced scene.
A reduction edits the opacity and color fields in one of two ways, by deleting a primitive or by replacing two primitives by one.
\Cref{lem:T,lem:C} bound the change of a pixel by the change of the opacity field along its ray, \cref{lem:Cc} accounts for recoloring, and \cref{lem:merge} integrates over a plane of parallel rays to obtain a spatial field bound.
A tilde marks quantities in the reduced scene, and proofs appear in the supplementary material.
The lemmas apply to the continuous model under their stated assumptions. Their transfer to the rasterizer depends on projection, filtering, sorting, and color approximation errors.
\Cref{sec:prune} gives a separate single-removal bound directly for alpha compositing.

\begin{restatable}[ray transmittance]{lemma}{lemT}
\label{lem:T}
For every $t$, $|T(t) - \tilde T(t)| \le \max\big(T(t),\tilde T(t)\big)\,|A(t) - \tilde A(t)| \le \int_0^t |\sigma - \tilde\sigma|\,ds$.
\end{restatable}
A ray sees a change of the field only through the transmittance in front of it, so the field behind an opaque surface, or off every target ray, can be removed without changing the renders from the target cameras.

\begin{restatable}[ray color]{lemma}{lemC}
\label{lem:C}
If $\tilde c = c$ and $c$ has total variation $\mathrm{TV}(c)$ along the ray, then $|C - \tilde C| \le \big(1 + \mathrm{TV}(c)\big)\,\|\sigma - \tilde\sigma\|_{L^1(\mathrm{ray})}$.
\end{restatable}
\Cref{lem:C} relates pixel error to field change along the ray, with a coefficient determined by the color variation.

A merge also changes the color field, which \cref{lem:C} holds fixed.
\begin{restatable}[recolored ray]{lemma}{lemCc}
\label{lem:Cc}
In general, $|C - \tilde C| \le \big(1 + \mathrm{TV}(c)\big)\,\|\sigma - \tilde\sigma\|_{L^1(\mathrm{ray})} + \int_0^\infty \tilde T\tilde\sigma\,|c - \tilde c|\,dt$, and the last term is at most $\sup |c - \tilde c|$ over the support of $\tilde T\tilde\sigma$.
\end{restatable}
A replacement that changes the color of the field pays, on top of that, for the color difference wherever the replacement is still seen.

Summing \cref{lem:C} over a plane of parallel rays prices the replacement of two primitives by one on all rays at once: the $L^1$ distance along each ray becomes the $L^1$ distance of the fields in space, which depends only on the pair and its merge.
\begin{restatable}[parallel rays]{lemma}{lemMerge}\leavevmode %
\label{lem:merge}
Let the rays be parallel, indexed by $y$ in the plane $\Pi$ orthogonal to them, and let $\mathrm{TV}(c) \le \tau$ on every ray. Under the assumption of \cref{lem:C}, $\int_\Pi |C - \tilde C|\,dy \le (1+\tau)\,\|\sigma - \tilde\sigma\|_{L^1(\mathbb{R}^3)}$.
If the reduction replaces $i$ and $j$ by one primitive of mass $m_m$ and normalized density $q_m$, and $\phi_{ij} = (\alpha_i g_i + \alpha_j g_j)/(m_i + m_j)$ is the normalized pair, then
\begin{align*}
\|\sigma - \tilde\sigma\|_{L^1(\mathbb{R}^3)} &\le (m_i + m_j)\sqrt{2\,\mathrm{KL}(\phi_{ij}\,\|\,q_m)}\\
&\quad + |m_i + m_j - m_m|.
\end{align*}
\end{restatable}
The field bound separates shape error from mass discrepancy.
For a fixed pair, moment matching minimizes the KL shape term over single-Gaussian replacements.
This does not minimize the mass or recoloring terms, nor the error of a sequence of merges.
The spatial expression is independent of viewing direction.

\paragraph{Two principles.}
The analysis motivates two operations: remove primitives with little contribution to the target rays, and represent nearby visible primitives by a shared replacement.
The transmittance bound weights changes in optical depth by visibility, accounting for the reduced influence of occluded primitives on the rendered image.
For visible neighbors, approximating their combined field with a single primitive can preserve contributions that would be lost by removing either member.
The spatial bound controls this approximation error through separate shape and mass terms.
\method first prunes primitives with low contribution to the target views, then merges neighboring survivors.
Moment matching sets the replacement geometry by minimizing the KL shape term. The coverage handover and center-distance pair order are practical choices evaluated by ablation.

\subsection{Stage I: visibility prune}
\label{sec:prune}

Stage I removes the first class, the primitives that paint almost nothing on the target rays.
For a single removal with fixed projected opacities and depth order, full alpha compositing in \cref{eq:render} gives an exact counterpart of \cref{lem:T}.
Let $B_{p,i}$ be the color composited from the primitives behind $i$ on pixel $p$.
Removing $i$ alone changes the pixel by exactly $C_p - \tilde C_p = w_{p,i}\,(c_i - B_{p,i})$, so for colors in $[0,1]$ the summed absolute change over all pixels of all target cameras is at most the accumulated blending weight
\begin{equation}
W_i = \textstyle\sum_{v \in \mathcal{V}} \sum_{p} w^{v}_{p,i}.
\label{eq:visibility}
\end{equation}
Within this fixed composition, $W_i=0$ implies zero removal error.

To compute the blending weights, we render a scalar $u_i$ in place of each primitive's color.
The pixel value $C_p = \sum_i w_{p,i} u_i$ is linear in these scalars because the blending weights are independent of $u$.
Therefore,
\begin{equation}
\frac{\partial}{\partial u_i} \sum_p C_p = \sum_p w_{p,i}.
\label{eq:identity}
\end{equation}
A single backward pass of the summed pixel values gives the accumulated blending weight for every primitive in a camera view.
This identity is exact for the blending weights evaluated by the rasterizer.

Our prune score multiplies the visibility by a weak volume factor,
\begin{equation}
S_i = W_i \,\big(\nu_i / \bar \nu\big)^{\gamma},
\label{eq:score}
\end{equation}
with $\bar \nu$ the $10$th percentile of the volumes and $\gamma=0.1$.
The volume factor is an empirical preference for larger primitives at similar visibility.
Sorting $W_i$ in decreasing order gives the smallest count $K_\epsilon$ whose cumulative weight reaches $(1-\epsilon)\sum_i W_i$.
Stage I keeps the $K=\min(N,\max(M,K_\epsilon,\operatorname{round}(3\rho N)))$ primitives with highest $S_i$.
This coverage-derived count gives a scene-dependent handover (\cref{sec:ablation}). Since $S_i$ can reorder primitives relative to $W_i$, the selected set can retain less than the target share $1-\epsilon$.

\subsection{Stage II: mixture-reduction merge}
\label{sec:merge}

Stage II replaces neighboring survivors by their moment-matched Gaussian, nearest centers first.
The shape term of \cref{lem:merge} motivates the replacement geometry. The pair order is an empirical choice.

\paragraph{Merge operator.}
With the mass shares $\pi_i = m_i/(m_i+m_j)$ and $\pi_j = 1-\pi_i$, the merged primitive takes the mean and covariance of the normalized pair $\phi_{ij}$,
\begin{align}
\mu_m &= \pi_i \mu_i + \pi_j \mu_j, \label{eq:mm-mean}\\
\Sigma_m &= \pi_i\big(\Sigma_i + d_i d_i^\top\big) + \pi_j\big(\Sigma_j + d_j d_j^\top\big), \label{eq:mm-cov}
\end{align}
with $d_i = \mu_i - \mu_m$ and $d_j = \mu_j - \mu_m$.
These moments define the Gaussian $q_m$ that minimizes $\mathrm{KL}(\phi_{ij}\,\|\,q_m)$~\cite{runnalls2007}, and hence the shape term of \cref{lem:merge}, among all single Gaussians.
The spread terms $d_i d_i^\top$ and $d_j d_j^\top$ stretch the merged primitive along the line between the members, while also adding density between them.
Its SH coefficients are the mass-weighted mean $h_m = \pi_i h_i + \pi_j h_j$, and its opacity is
\begin{equation}
\alpha_m = \alpha_i + \alpha_j - \alpha_i\alpha_j,
\label{eq:over}
\end{equation}
the opacity that a ray through the common center of two coincident primitives accumulates.
This rule keeps opacity in $(0,1)$ but generally changes mass.
Preserving mass would require opacity $2\alpha_i$ for two coincident copies, which can exceed one.
The bounded-opacity choice therefore incurs the mass discrepancy of \cref{lem:merge}. The averaged SH coefficients also change color, as accounted for by \cref{lem:Cc}.

\paragraph{Pair order.}
The order fixes which partner each primitive gets, since a pass merges most of the survivors.
We order pairs by the squared distance of their centers,
\begin{equation}
D(i,j) = \|\mu_i - \mu_j\|^2 ,
\label{eq:kl-cost}
\end{equation}
nearest first.
This score does not evaluate the KL bound or include mass and color.
\Cref{tab:pair-order} compares it with KL-based scores at a fixed handover.

\paragraph{Schedule.}
The merge runs in passes.
Each pass builds the $k$-nearest-neighbor graph of the centers, scores every edge by \cref{eq:kl-cost}, selects at most $\lfloor K/2\rfloor$ disjoint pairs greedily in order of increasing cost, stopping at $M$, and replaces each selected pair by its merge.

\section{Experiments}
\label{sec:exp}

We evaluate reconstruction quality, the roles of pruning and merging, and adaptation to selected views.

\begin{table*}[t]
  \centering
  \caption{\textbf{Comparison with training-free reduction methods} at $\rho = 0.1$ on 3DGS-MCMC bases, mean over the scenes of each dataset (GHAP fails on \emph{stump}), single runs. LPIPS uses VGG.
    In all tables, shading marks \colorbox{tabfirst}{\textbf{first}}, \colorbox{tabsecond}{second}, and \colorbox{tabthird}{third} place.}
  \label{tab:main}
  \small
  \setlength{\tabcolsep}{6pt}
  \begin{tabular}{@{}llccc@{\hspace{22pt}}ccc@{\hspace{22pt}}ccc@{}}
    \toprule
    & & \multicolumn{3}{c}{Mip-NeRF\,360} & \multicolumn{3}{c}{Tanks\&Temples} & \multicolumn{3}{c}{Deep Blending} \\
    \cmidrule(r{22pt}){3-5} \cmidrule(r{22pt}){6-8} \cmidrule{9-11}
    & Method & PSNR$\uparrow$ & SSIM$\uparrow$ & LPIPS$\downarrow$ & PSNR$\uparrow$ & SSIM$\uparrow$ & LPIPS$\downarrow$ & PSNR$\uparrow$ & SSIM$\uparrow$ & LPIPS$\downarrow$ \\
    \midrule
    Base & \textcolor{black!50}{3DGS-MCMC} & \textcolor{black!50}{28.25} & \textcolor{black!50}{0.841} & \textcolor{black!50}{0.213} & \textcolor{black!50}{24.39} & \textcolor{black!50}{0.865} & \textcolor{black!50}{0.174} & \textcolor{black!50}{29.16} & \textcolor{black!50}{0.910} & \textcolor{black!50}{0.311} \\
    \midrule
    \multirow{2}{*}{Naive} & Random                                    & 13.11 & 0.363 & 0.580 & 11.53 & 0.400 & 0.576 & 13.55 & 0.638 & 0.592 \\
     & Opacity                                   & 19.47 & 0.578 & 0.448 & 18.55 & 0.667 & 0.402 & \second{25.79} & \third{0.852} & \second{0.402} \\
    \midrule
    \multirow{3}{*}{Pruning} & PUP\,3D-GS~\cite{hanson2025pup}           & 13.69 & 0.460 & 0.487 & 11.72 & 0.539 & 0.435 & 13.88 & 0.639 & 0.512 \\
     & LightGaussian~\cite{fan2024lightgaussian} & 19.41 & 0.600 & \third{0.436} & \second{19.03} & \first{0.688} & \first{0.373} & 25.28 & 0.845 & 0.422 \\
     & REFINE~\cite{chen2026refine}             & \third{20.11} & \third{0.605} & 0.440 & \third{18.79} & \third{0.670} & \third{0.399} & \third{25.69} & \second{0.852} & \third{0.407} \\
    \midrule
    \multirow{2}{*}{Merging} & GHAP~\cite{wang2025ghap}                  & 17.90 & 0.525 & 0.527 & 15.21 & 0.517 & 0.518 & 22.83 & 0.804 & 0.479 \\
     & NanoGS~\cite{xiong2026nanogs}             & \second{22.09} & \second{0.635} & \second{0.429} & 18.33 & 0.646 & 0.423 & 25.64 & 0.851 & 0.413 \\
    \midrule
    Combined & \method                                      & \first{23.42} & \first{0.660} & \first{0.401} & \first{20.14} & \second{0.681} & \second{0.386} & \first{27.38} & \first{0.873} & \first{0.380} \\
    \bottomrule
  \end{tabular}
\end{table*}

\subsection{Experimental setup}
\label{sec:exp:setup}

We evaluate on Mip-NeRF\,360~\cite{barron2022mipnerf360}, Tanks\&Temples~\cite{knapitsch2017tanks} and Deep Blending~\cite{hedman2018deepblending} with the default 3DGS test split.
We reduce both 3DGS-MCMC~\cite{kheradmand2024mcmc} scenes trained with gsplat~\cite{ye2025gsplat} and vanilla 3DGS~\cite{kerbl2023} scenes to test reduction with and without opacity regularization.
Every method reduces each scene to $\rho \in \{0.5, 0.3, 0.2, 0.1, 0.05\}$ of its primitives without fine-tuning, and we report PSNR, SSIM and LPIPS at $\rho = 0.1$ unless stated otherwise.
The target cameras are the training cameras unless stated otherwise. Their images are not inputs to the reduction. All methods use the same gsplat renderer. Metrics average test views within each scene, then scenes equally.
Baselines include pruning with LightGaussian~\cite{fan2024lightgaussian}, PUP\,3D-GS~\cite{hanson2025pup} and REFINE~\cite{chen2026refine}, merging with GHAP~\cite{wang2025ghap} and NanoGS~\cite{xiong2026nanogs}, random subsampling, and opacity pruning.
LightGaussian and PUP are evaluated as pruning components without their fine-tuning stages. \method uses $95\,\%$ blending-weight coverage to set the survivor count and $16$ nearest neighbors for merging. Baseline implementations and settings are detailed in the supplement.

\begin{table}[!t]
  \centering
  \caption{\textbf{Reduction on vanilla 3DGS bases.} Mean over the $9$ Mip-NeRF\,360 scenes at $\rho = 0.1$, single runs. The full model is not ranked.}
  \label{tab:vanilla-360}
  \small
  \setlength{\tabcolsep}{3.5pt}
  \begin{tabular*}{\columnwidth}{@{\extracolsep{\fill}}llccc@{}}
    \toprule
    & Method & PSNR$\uparrow$ & SSIM$\uparrow$ & LPIPS$\downarrow$ \\
    \midrule
    Base & \textcolor{black!50}{3DGS} & \textcolor{black!50}{27.06} & \textcolor{black!50}{0.806} & \textcolor{black!50}{0.255} \\
    \midrule
    \multirow{2}{*}{Naive} & Random                       & 12.53 & 0.272 & 0.608 \\
                           & Opacity                      & 15.37 & 0.377 & 0.555 \\
    \midrule
    \multirow{3}{*}{Pruning} & PUP\,3D-GS~\cite{hanson2025pup}           & 15.91 & 0.530 & \third{0.451} \\
                             & LightGaussian~\cite{fan2024lightgaussian} & \third{19.52} & \second{0.613} & \first{0.413} \\
                             & REFINE~\cite{chen2026refine}              & 18.72 & 0.566 & 0.470 \\
    \midrule
    \multirow{2}{*}{Merging} & GHAP~\cite{wang2025ghap}      & 17.42 & 0.444 & 0.543 \\
                             & NanoGS~\cite{xiong2026nanogs} & \second{21.97} & \third{0.586} & 0.473 \\
    \midrule
    Combined & \method & \first{22.65} & \first{0.617} & \second{0.438} \\
    \bottomrule
  \end{tabular*}
\end{table}

\begin{figure}[!b]\centering\includegraphics{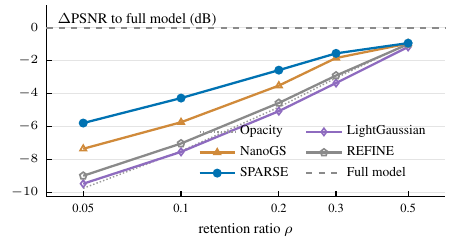}
\caption{\textbf{PSNR across retention ratios.} Mean change from the full model (dashed) over $13$ scenes, without fine-tuning. At $\rho=0.5$, the survivor floor disables pruning.}\label{fig:rho}\end{figure}

\subsection{Comparison with training-free methods}
\label{sec:main}

\Cref{tab:main,fig:rho} show that \method is the only method above opacity pruning on every dataset and at every retention ratio.
At $\rho = 0.1$, it achieves the highest PSNR on all three datasets and also leads in SSIM and LPIPS except on Tanks\&Temples, where LightGaussian remains ahead.
On vanilla 3DGS bases (\cref{tab:vanilla-360}), the setting commonly used in prior work, all published baselines outperform opacity pruning, while \method retains the highest PSNR and SSIM, with LPIPS second to LightGaussian.
On MCMC bases, NanoGS falls below opacity pruning on two of the three datasets.
The contrast shows that the baselines' advantage over opacity pruning depends on the base representation.
It is consistent with opacity regularization leaving fewer faint primitives that can be removed with little effect on the image.

\begin{figure}[!b]
  \centering
  \includegraphics[width=\columnwidth]{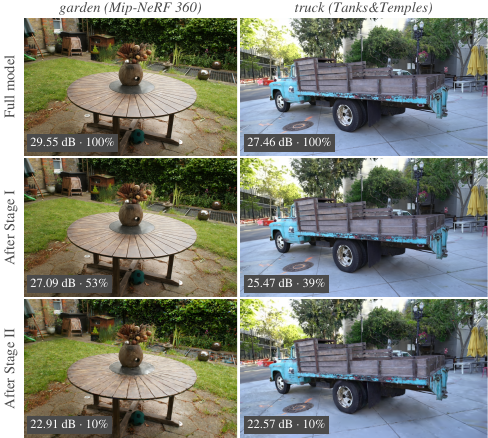}
  \caption{\textbf{Pruning followed by merging.} Columns: \emph{garden} and \emph{truck}. Rows: full model, after pruning, and after merging to $\rho=0.1$.
  Badges show full-view PSNR and the percentage of primitives retained. Each scene uses the test view with median final-model PSNR.}
  \label{fig:stages}
\end{figure}

\begin{figure*}[!t]
  \centering
  \includegraphics[width=\linewidth]{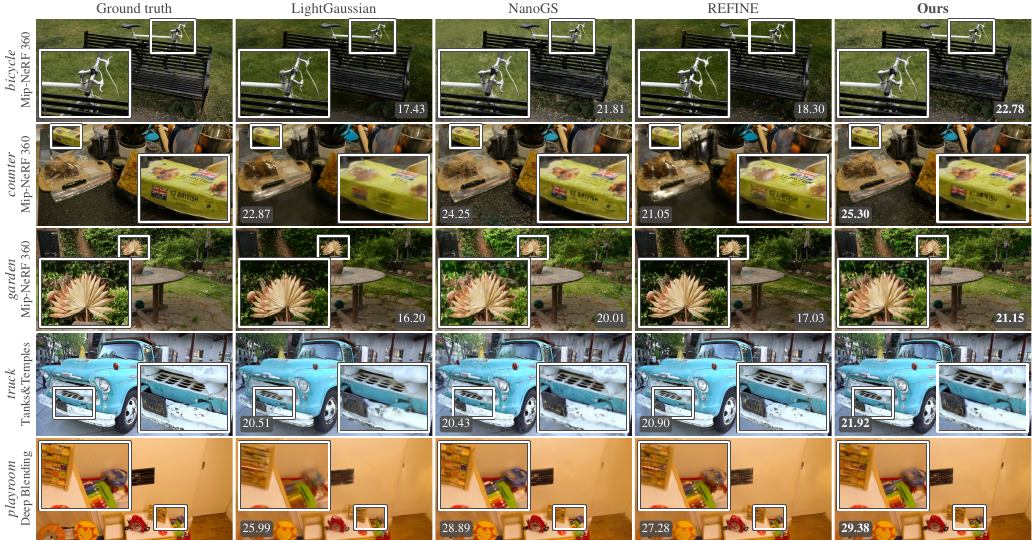}
  \caption{\textbf{Qualitative results} at $\rho=0.1$ without fine-tuning. Each scene uses the test view with the median PSNR gap between \method and the better of LightGaussian and NanoGS. Labels show full-view PSNR in dB.
    LightGaussian loses texture and lettering, while NanoGS blurs thin structures. NanoGS retains sharper xylophone detail on \emph{playroom}.}
  \label{fig:qual}
\end{figure*}

\Cref{tab:stages,tab:handover} separate the pair-order, pruning, and handover choices.
At the same output budget, combining our two stages outperforms either stage alone. Reversing the stages at the same handover loses $2.5$\,dB at $\rho = 0.1$ (\cref{sec:ablation}), supporting pruning before merging.
Center-distance ordering improves on NanoGS's ordering both for merging alone and after the same Stage I.
Adding pruning and then replacing the fixed handover with coverage further improves PSNR in this sequence of configurations.

REFINE outperforms our pruning stage alone, but the two achieve similar PSNR when followed by our merge.
Both the NanoGS and REFINE hybrids retain our coverage-selected handover. Their strong results support the complementarity of pruning and merging, without requiring a uniformly superior pruning score.
\Cref{fig:stages} illustrates the visual effect of the two stages: pruning preserves the main scene structures but reduces fine texture.
Merging to $10\,\%$ of the original primitives further smooths the grass in \emph{garden} and the surface details in \emph{truck}.

\method outperforms every pruning baseline and NanoGS on all six indoor scenes.
Its lead over NanoGS grows as the budget shrinks (\cref{fig:rho}): it is absent at $\rho = 0.5$, where Stage I prunes nothing, and reaches $1.6$\,dB at $\rho = 0.05$, paired over the $13$ scenes with a $95\,\%$ paired scene-bootstrap interval of $1.1$ to $2.1$\,dB.
Per-scene and per-dataset results appear in the supplementary material.
The qualitative comparison in \cref{fig:qual} also shows local tradeoffs: REFINE retains some lettering more sharply, and NanoGS preserves the xylophone on \emph{playroom} better despite our higher full-view PSNR.

\subsection{Removal error and merge ordering}
\label{sec:lemma-exp}

\begin{table}[!t]
  \centering
  \caption{\textbf{Combining pruning and merging.} Mean over $13$ scenes at $\rho=0.1$, single runs. Columns identify each stage, with a dash for an omitted stage. All hybrids use the same coverage-selected handover count per scene. $^\dagger$GHAP excludes \emph{stump} after failure ($12$ scenes).}
  \label{tab:stages}
  \small
  \setlength{\tabcolsep}{3.5pt}
  \begin{tabular*}{\columnwidth}{@{\extracolsep{\fill}}lllccc@{}}
    \toprule
    & Stage I    & Stage II & PSNR$\uparrow$ & SSIM$\uparrow$ & LPIPS$\downarrow$ \\
    \midrule
    \multirow{3}{*}{Pruning} & \method    & --       & 20.26 & 0.651 & 0.424 \\
                           & PUP\,3D-GS & --       & 13.42 & 0.500 & 0.483 \\
                           & REFINE     & --       & 20.77 & 0.653 & 0.429 \\
    \midrule
    \multirow{3}{*}{Merging} & --         & NanoGS   & 22.06 & 0.670 & 0.425 \\
                           & --         & GHAP     & 18.28 & 0.570 & 0.517$^\dagger$ \\
                           & --         & \method  & 22.58 & 0.671 & 0.423 \\
    \midrule
    \multirow{5}{*}{Combined} & \method    & NanoGS   & \third{23.21} & \first{0.696} & \second{0.397} \\
                           & \method    & GHAP     & 20.82 & 0.625 & 0.459 \\
                           & PUP\,3D-GS & \method  & 20.70 & 0.671 & 0.411 \\
                           & REFINE     & \method  & \second{23.47} & \third{0.695} & \third{0.398} \\
                           & \method    & \method  & \first{23.53} & \second{0.696} & \first{0.396} \\
    \bottomrule
  \end{tabular*}
\end{table}

\begin{figure}[!t]\centering\includegraphics{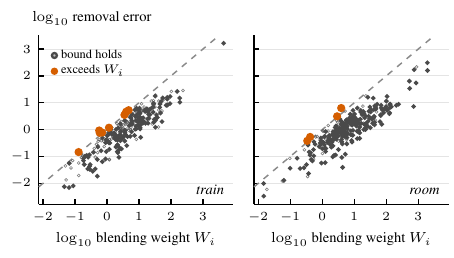}
\caption{\textbf{Single-removal error and blending weight.} Largest per-channel sum of absolute pixel changes over $50$ target cameras versus $W_i$ (dashed bound). Open markers violate the $[0,1]$ color assumption.}\label{fig:bound}\end{figure}

\paragraph{Stage I: Removal bound.}
On \emph{train} and \emph{room}, we sample $300$ primitives per scene across the range of $W_i$ and remove each separately, measuring absolute pixel changes summed per channel over $50$ target cameras and taking the largest channel sum (\cref{fig:bound}).
The bound holds for all samples satisfying the color assumption. The $12$ violations have view-dependent colors outside $[0,1]$.
The rank correlation with removal error is $0.9$ for $W_i$, against $0.8$ for opacity, supporting its use as a ranking score.

\paragraph{Stage II: Pair scores.}
\Cref{tab:pair-order} supports center-distance ordering at a fixed handover. The NanoGS hybrid in \cref{tab:stages} extends the comparison to the final coverage handover on all $13$ scenes.
The mass-weighted score combines an estimated KL shape term, mass discrepancy, and an SH penalty.
It is not a certified image-error bound, and final PSNR does not measure the tightness or ranking correlation of \cref{lem:merge}.

\begin{table}[!t]
  \centering
    \caption{\textbf{Pair-order ablation} on \emph{train}, \emph{room}, \emph{bonsai}, \emph{counter}, and \emph{kitchen}. Single runs at $\rho=0.1$ use fixed handover at $3\rho N$ rather than coverage. Only the KL-based scores include an SH penalty.}
  \label{tab:pair-order}
    \small
  \begin{tabular*}{\columnwidth}{@{\extracolsep{\fill}}lccc@{}}
    \toprule
    Pair score & PSNR$\uparrow$ & SSIM$\uparrow$ & LPIPS$\downarrow$ \\
    \midrule
    Center distance & 24.45 & 0.784 & 0.370 \\
    KL-based (NanoGS) & 23.99 & 0.783 & 0.372 \\
    Mass-weighted KL-based & 24.07 & 0.766 & 0.392 \\
    \bottomrule
  \end{tabular*}
\end{table}

A linearized renderer also fails to rank the tested merges: on $300$ nearest-neighbor pairs in each of \emph{train} and \emph{room}, its rank correlation with image error is zero, versus $0.73$ and $0.79$ for single removals.
The supplementary displacement analysis shows where the local approximation breaks down.
This negative result does not validate the KL bound or establish that camera-dependent scores are unnecessary.

\subsection{Balancing pruning and merging}
\label{sec:ablation}

\begin{table}[!ht]
  \centering
  \caption{\textbf{Balancing pruning and merging.} Mean PSNR over $13$ scenes for fixed handovers at $\kappa\rho N$, blending-weight coverage $1-\epsilon$, and the best $\kappa$ per scene. $\kappa=1$ prunes only.}
  \label{tab:handover}
  \small
  \setlength{\tabcolsep}{4pt}
  \begin{tabular}{@{}lccccccc@{}}
    \toprule
         & \multicolumn{3}{c}{fixed $\kappa$} & \multicolumn{3}{c}{coverage $1-\epsilon$} & best $\kappa$ \\
    \cmidrule(lr){2-4}\cmidrule(lr){5-7}
    $\rho$ & 1     & 3     & 5     & 0.90  & \textbf{0.95} & 0.98 & per scene \\
    \midrule
    0.05 & 18.32 & 21.10 & 21.99 & 21.98 & 22.01 & 21.73 & 22.25 \\
    0.1  & 20.26 & 23.23 & 23.44 & 23.47 & 23.53 & 23.40 & 23.75 \\
    0.2  & 22.73 & 25.22 & 24.73 & 25.22 & 25.22 & 25.25 & 25.32 \\
    0.3  & 24.44 & 26.25 & --    & \multicolumn{3}{c}{26.25} & -- \\
    0.5  & 26.63 & 26.87 & --    & \multicolumn{3}{c}{26.87} & -- \\
    \bottomrule
  \end{tabular}
\end{table}

\paragraph{Hand-over point.}
We compare fixed handovers with the coverage rule in \cref{tab:handover}.
Reducing from $0.3\,N$ to $0.1\,N$ costs $1.2$\,dB by merging but $4.2$\,dB by continued pruning.
The best fixed handover retains a larger fraction of the scene as $\rho$ increases, so one fixed factor does not perform best across budgets.

\paragraph{Coverage.}
Across these scenes, the shortest $W_i$-ranked prefix carrying $95\,\%$ of the weight contains $25$--$53\,\%$ of the primitives.
At $\rho=0.1$, the $S_i$-ranked sets retain $94.46$--$96.19\,\%$, with $11$ of $13$ scenes below $95\,\%$ (cached-score audit in the supplement).
Coverage targets from $0.90$ to $0.98$ give similar PSNR (\cref{tab:handover}), and we use $0.95$ throughout.
A shared coverage setting adapts the handover across scenes and budgets, reducing dependence on a budget-specific fixed factor.

\subsection{Choosing target views}
\label{sec:targeted-main}
At $\rho=0.1$ with a fixed handover at $\kappa=3$, we change only the target views used by Stage I.
Each of the $13$ scenes contributes two opposite quarters of the capture's azimuth range, whose results are averaged per scene.
Using sector cameras instead of all training cameras gains $1.2$\,dB inside and $2.3$\,dB on an interpolated path, but loses $6.6$\,dB outside.
Inside/outside use held-out images, while the path measures fidelity to full-model renders. Detailed results appear in the supplementary material.
This evaluates fixed handover, not the final coverage rule. No spatial region mask is used.

\paragraph{Scope and limitations.}
The merge analysis assumes explicit color and projection conditions. Opacity changes, unbounded SH colors, and greedy merge interactions limit its transfer to rasterized reductions.
Target cameras must cover the views that matter.
Primitive-count comparisons do not establish hardware-specific memory or frame-rate gains.

\section{Conclusion}
\label{sec:conclusion}
\method reduces a trained 3DGS scene to a fraction of its primitives without images, training or fine-tuning.
The analysis distinguishes primitives that contribute little to selected views from visible neighbors that can share a replacement.
The removal bound motivates the blending-weight criterion, while the merge bound explains the moment-matched geometry through its KL shape term.
Combining these operations with an empirically chosen handover and pair order improves quality over either operation alone.
At a tenth of the primitives, \method is the only method above opacity pruning on every dataset and leads the closest competitor by $1.1$ to $1.6$\,dB.
A trained scene can therefore be adapted to a new primitive budget using chosen camera poses, without recovering its original images.

\section*{LLM Usage Statement}

Language models from Anthropic and OpenAI supported implementation, experiment execution, and manuscript editing, with limited involvement in research ideation.
Responsibility for the methodology, results, and claims rests entirely with the authors.

\clearpage
\setcounter{page}{1}
\renewcommand{\thepage}{S\arabic{page}}
\maketitlesupplementary

\setcounter{section}{0}
\renewcommand{\thesection}{\Alph{section}}
\setcounter{table}{0}
\renewcommand{\thetable}{S\arabic{table}}
\setcounter{figure}{0}
\renewcommand{\thefigure}{S\arabic{figure}}
\setcounter{equation}{0}
\renewcommand{\theequation}{S\arabic{equation}}
\renewcommand{\topfraction}{0.95}
\renewcommand{\bottomfraction}{0.9}
\renewcommand{\textfraction}{0.03}
\renewcommand{\floatpagefraction}{0.9}
\setcounter{topnumber}{4}
\setcounter{bottomnumber}{3}
\setcounter{totalnumber}{6}
\renewcommand{\dbltopfraction}{0.92}
\renewcommand{\dblfloatpagefraction}{0.9}
\setcounter{dbltopnumber}{3}
\makeatletter
\setlength{\@fptop}{0pt}
\setlength{\@fpbot}{0pt plus 1fil}
\setlength{\@dblfptop}{0pt}
\setlength{\@dblfpbot}{0pt plus 1fil}
\makeatother

\renewcommand{\theHsection}{supp.\arabic{section}}
\renewcommand{\theHfigure}{supp.\arabic{figure}}
\renewcommand{\theHtable}{supp.\arabic{table}}
\renewcommand{\theHequation}{supp.\arabic{equation}}

\captionsetup{hypcap=false}
\setlength{\textfloatsep}{10pt plus 2pt minus 2pt}
\setlength{\dbltextfloatsep}{10pt plus 2pt minus 2pt}
\setlength{\intextsep}{9pt plus 2pt minus 2pt}
\raggedbottom
\Cref{sec:proofs} proves the rendering-error bounds and \cref{sec:repro} gives the evaluation protocol. \Cref{sec:supp:scenes,sec:supp:qualitative} report per-scene and visual results, and \cref{sec:supp:analysis,sec:supp:ablation,sec:supp:targets} cover the merge diagnostics, the ablations, and target views.

\section{Proofs of the rendering-error bounds}
\label{sec:proofs}

The proofs follow the order of \cref{sec:lemma}.
The per-ray bounds of \cref{lem:T,lem:C,lem:Cc} hold for the continuous rendering model, and integrating \cref{lem:C,lem:Cc} over parallel rays gives the spatial merge bound of \cref{lem:merge}, whose KL shape term is minimized by moment matching.
The single-removal bound of \cref{sec:prune} and its extension to sets of primitives are then proved directly for the alpha compositing that the rasterizer executes.

\subsection{Per-ray bounds}
A scene of $N$ primitives defines the opacity field $\sigma(x) = \sum_{i=1}^{N} \alpha_i\, g_i(x)$, where primitive $i$ has opacity $\alpha_i \in (0,1)$ and the unnormalized Gaussian $g_i(x) = \exp\!\big(-\tfrac{1}{2}(x-\mu_i)^\top \Sigma_i^{-1} (x-\mu_i)\big)$ with center $\mu_i$ and covariance $\Sigma_i$.
For a viewing direction $d$ and one color channel, primitive $i$ has color $c_i(d)$, and the mixture defines the color field $c(x,d) = \sum_i \alpha_i g_i(x)\, c_i(d)/\sigma(x)$ where $\sigma(x) > 0$, and zero otherwise.
Along a ray $r(t)$, $t \ge 0$, we write $\sigma(t)$ and $c(t)$ for the two fields at $r(t)$.
The ray accumulates the optical depth $A(t) = \int_0^t \sigma\,ds$, has transmittance $T(t) = e^{-A(t)}$, and receives the color $C = \int_0^\infty T\sigma c\,dt$ from a color field $c(t) \in [0,1]$.
The color-range assumptions apply separately to each channel.
The total variation of $c$ along the ray is $\mathrm{TV}(c)$, and the $L^1$ norm along the ray is $\|f\|_{L^1(\mathrm{ray})} = \int_0^\infty |f|\,dt$.
A tilde marks quantities of the reduced scene. A merge generally changes the color field as well as the opacity field.

\lemT*
\begin{proof}
By the mean value theorem for $x \mapsto e^{-x}$, $|e^{-A} - e^{-\tilde A}| = e^{-\xi}|A - \tilde A|$ for some $\xi$ between $A$ and $\tilde A$, and $e^{-\xi} \le e^{-\min(A,\tilde A)} = \max(T,\tilde T)$, which gives the first inequality.
The second follows from $|A(t) - \tilde A(t)| \le \int_0^t |\sigma - \tilde\sigma|\,ds$ and $\max(T,\tilde T) \le 1$.
\end{proof}

\lemC*
\begin{proof}
Since $T' = -\sigma T$ and $T(0) = 1$, integration by parts gives
\begin{equation*}
C = -\int_0^\infty T' c\,dt = c(0) - c(\infty)\,T(\infty) + \int_0^\infty T\,dc,
\end{equation*}
where $\int T\,dc$ is a Stieltjes integral, equal to $\int T c'\,dt$ for differentiable $c$, and $c(\infty)$ exists because $c$ has bounded variation.
The reduced scene keeps the color field, $\tilde c = c$, so subtracting the same identity for $\tilde\sigma$ cancels $c(0)$ and leaves
\begin{equation*}
|C - \tilde C| \le |c(\infty)|\,|T(\infty) - \tilde T(\infty)| + \sup_t |T - \tilde T|\,\mathrm{TV}(c).
\end{equation*}
\Cref{lem:T} bounds both differences of transmittance by $\|\sigma - \tilde\sigma\|_{L^1(\mathrm{ray})}$, and $|c(\infty)| \le 1$.
\end{proof}

\lemCc*
\begin{proof}
Write $C(\sigma, c)$ for the ray color of opacity field $\sigma$ under color field $c$, so that $C = C(\sigma,c)$ and $\tilde C = C(\tilde\sigma,\tilde c)$.
Then
\begin{equation*}
C - \tilde C = \big[C(\sigma,c) - C(\tilde\sigma,c)\big] + \int_0^\infty \tilde T\tilde\sigma\,(c - \tilde c)\,dt.
\end{equation*}
\Cref{lem:C} bounds the bracket, whose two terms share the color field $c$.
The weight $\tilde T\tilde\sigma = -\tilde T'$ is nonnegative and integrates to $1 - \tilde T(\infty) \le 1$, which bounds the second term by $\sup|c - \tilde c|$ over its support.
\end{proof}

\paragraph{Removal along a ray.}
With all primitive colors in $[0,1]$, deleting a set $R$ of primitives changes the ray color by at most the visible removed density,
\begin{equation*}
|C - \tilde C| \le \int_0^\infty T\,(\sigma - \tilde\sigma)\,dt.
\end{equation*}
After the deletion, $\tilde\sigma = \sigma - \sum_{k\in R}\alpha_k g_k$ and $\tilde\sigma\tilde c = \sigma c - \sum_{k\in R}\alpha_k g_k c_k$, so $\tilde\sigma \le \sigma$, $\tilde T \ge T$, and $\tilde c \in [0,1]$.
Write $C - \tilde C = X - Y$ with $X = \int_0^\infty T(\sigma c - \tilde\sigma\tilde c)\,dt$ and $Y = \int_0^\infty (\tilde T - T)\,\tilde\sigma\tilde c\,dt$.
Both lie in $[0, \int_0^\infty T(\sigma - \tilde\sigma)\,dt]$.
For $X$, the integrand satisfies $0 \le \sigma c - \tilde\sigma\tilde c = \sum_{k\in R}\alpha_k g_k c_k \le \sigma - \tilde\sigma$.
For $Y$, the integrand is nonnegative, $\tilde c \le 1$, and $\int_0^\infty (\tilde T - T)\tilde\sigma\,dt = T(\infty) - \tilde T(\infty) + \int_0^\infty T(\sigma - \tilde\sigma)\,dt$ with $T(\infty) \le \tilde T(\infty)$.
Hence $|C - \tilde C| = |X - Y|$ is at most the length of this interval.
The bound weights the removed density by the transmittance in front of it, so field behind an occluder changes the ray color little.

\subsection{Spatial merge bound and moment matching}
Primitive $i$ has volume $\nu_i = s_{i,1}s_{i,2}s_{i,3} = \det(\Sigma_i)^{1/2}$, the product of its three scales, and mass $m_i = \int \alpha_i g_i\,dx = (2\pi)^{3/2}\alpha_i\nu_i$.
A merge replaces primitives $i$ and $j$ by one primitive, marked by the index $m$, with opacity $\alpha_m$, Gaussian $g_m$, color $c_m$, mass $m_m$, and normalized density $q_m = \alpha_m g_m / m_m$.
The normalized pair $\phi_{ij} = (\alpha_i g_i + \alpha_j g_j)/(m_i + m_j)$ is a probability density, and $\mathrm{KL}(\phi\,\|\,q) = \int \phi\log(\phi/q)\,dx$ is measured in nats.
For \cref{lem:merge}, the rays are parallel and indexed by their intersection $y$ with the plane $\Pi$ orthogonal to them, and $\tau$ bounds the total variation of the color field on every ray.

\lemMerge*
\begin{proof}
For parallel rays, $(y,t)$ are Cartesian coordinates, so $dx = dy\,dt$ on the region that the rays sweep.
Integrating \cref{lem:C} over $\Pi$ and bounding the field integral over this region by its value over all of $\mathbb{R}^3$ gives
\begin{align*}
\int_\Pi |C - \tilde C|\,dy &\le (1+\tau)\int_\Pi \|\sigma - \tilde\sigma\|_{L^1(\mathrm{ray}(y))}\,dy\\
&\le (1+\tau)\,\|\sigma - \tilde\sigma\|_{L^1(\mathbb{R}^3)}.
\end{align*}
A merge changes the field by $\alpha_i g_i + \alpha_j g_j - \alpha_m g_m = (m_i+m_j)\phi_{ij} - m_m q_m$.
Adding and subtracting $(m_i + m_j)\, q_m$ and using $\|q_m\|_{L^1} = 1$ gives
\begin{equation*}
\|\sigma - \tilde\sigma\|_{L^1} \le (m_i + m_j)\,\|\phi_{ij} - q_m\|_{L^1} + |m_i + m_j - m_m|,
\end{equation*}
and Pinsker's inequality $\|\phi - q\|_{L^1} \le \sqrt{2\,\mathrm{KL}(\phi\,\|\,q)}$ gives the merge bound.
\end{proof}

\paragraph{Perspective rays.}
For a camera, the rays are parameterized by image coordinate $y$ and arc length $t$, with $dx = J(y,t)\,dy\,dt$ for the Jacobian $J$ of this change of variables.
Under the shared-color assumption $\tilde c = c$ and the uniform bound $\mathrm{TV}(c) \le \tau$, integration over the image gives $\int |C - \tilde C|\,dy \le (1+\tau)\int_{\mathrm{frustum}} |\sigma - \tilde\sigma|/J\,dx$.
Camera geometry thus enters through the ray-coordinate Jacobian, which equals one for parallel rays.

\paragraph{Recolored fields.}
A merge also changes the color field, so $\tilde c \ne c$ in general.
Integrating \cref{lem:Cc} instead of \cref{lem:C} over $\Pi$ bounds the additional color term by $\int_{\mathbb{R}^3} \tilde\sigma\,|c - \tilde c|\,dx$, since $\tilde T \le 1$.
With $\tilde\sigma(c - \tilde c) = (\tilde\sigma - \sigma)\,c + (\sigma c - \tilde\sigma \tilde c)$ and $|c| \le 1$, this gives
\begin{equation*}
\int_\Pi |C - \tilde C|\,dy \le (2+\tau)\,\|\sigma - \tilde\sigma\|_{L^1(\mathbb{R}^3)} + \|\sigma c - \tilde\sigma \tilde c\|_{L^1(\mathbb{R}^3)}.
\end{equation*}
For a merge, $\sigma c - \tilde\sigma\tilde c = \alpha_i g_i c_i + \alpha_j g_j c_j - \alpha_m g_m c_m$ for the viewing direction of the rays, so the color term also depends only on the pair and its merge.

\paragraph{Moment matching minimizes the KL shape term.}
Let $q_*$ be the Gaussian with the mean and covariance of $\phi_{ij}$, and let $q$ be any Gaussian with positive-definite covariance.
The log ratio $\log(q_*/q)$ is quadratic in position, so its expectation under $\phi_{ij}$ depends only on the first two moments of $\phi_{ij}$.
Since $\phi_{ij}$ and $q_*$ share these moments,
\begin{align*}
\mathrm{KL}(\phi_{ij}\,\|\,q)-\mathrm{KL}(\phi_{ij}\,\|\,q_*)
&= \mathbb{E}_{\phi_{ij}}[\log(q_*/q)]\\
&= \mathrm{KL}(q_*\,\|\,q) \ge 0.
\end{align*}
Thus the moment-matched Gaussian minimizes the shape term among single-Gaussian replacements, and it is the normalized density $q_m$ that the merge operator of \cref{eq:mm-mean,eq:mm-cov} produces.

\subsection{Removal bounds for alpha compositing}
The rasterizer projects each primitive $i$ to a low-pass filtered 2-D Gaussian $G_i$ and composites the primitives on each pixel $p$ in depth order, where $j \prec i$ means that $j$ lies in front of $i$ and $j \succ i$ that it lies behind $i$.
Primitive $i$ covers pixel $p$ with opacity $a_{p,i} = \alpha_i G_i(p)$, receives the transmittance $T_{p,i} = \prod_{j \prec i}(1 - a_{p,j})$ in front of it, and paints the blending weight $w_{p,i} = a_{p,i}T_{p,i}$, so that $C_p = \sum_i w_{p,i}\,c_i$ with $c_i$ the color of $i$ in the viewing direction of $p$.
Over the target cameras $\mathcal{V}$, primitive $i$ accumulates the blending weight $W_i = \sum_{v\in\mathcal{V}}\sum_p w^v_{p,i}$ of \cref{eq:visibility}, where $w^v_{p,i}$ is its blending weight on pixel $p$ of camera $v$.
Stage~I computes $W_i$ with the identity $\partial(\sum_p C_p)/\partial u_i = \sum_p w_{p,i}$ of \cref{eq:identity}, where $u_i$ is a scalar rendered in place of the color of $i$. This identity holds for the composition that the rasterizer executes.
The removal bounds below also assume that the contributing primitives and their depth order stay fixed, as in full alpha compositing. Opacity-dependent early termination can change the executed composition after a deletion.

\paragraph{Removal of one primitive.}
With all colors in $[0,1]$, removing primitive $i$ alone changes each channel of pixel $p$ by at most $w_{p,i}$, and summing over the pixels of all target cameras gives the bound $W_i$ of \cref{sec:prune}.
To see this, let $F_p = \sum_{j \prec i} w_{p,j} c_j$ be the color composited in front of $i$, and $B_{p,i} = \sum_{j \succ i} c_j\, a_{p,j} \prod_{i \prec k \prec j} (1 - a_{p,k})$ the color composited behind it, which lies in $[0,1]$ because its weights sum to at most one.
Then $C_p = F_p + T_{p,i}\big(a_{p,i} c_i + (1 - a_{p,i}) B_{p,i}\big)$, and without $i$ the pixel is $\tilde C_p = F_p + T_{p,i} B_{p,i}$.
The difference $C_p - \tilde C_p = a_{p,i} T_{p,i} (c_i - B_{p,i}) = w_{p,i}(c_i - B_{p,i})$ has absolute value at most $w_{p,i}$, since $c_i$ and $B_{p,i}$ lie in $[0,1]$.

\paragraph{Removal of a set.}
Under the same assumptions, deleting a set $R$ changes each channel of pixel $p$ by $|C_p - \tilde C_p| \le \sum_{i\in R} w_{p,i}$.
To see this, delete the members of $R$ from the pixel one at a time, back to front.
Every primitive in front of the next deleted one is still present, so its transmittance and blending weight keep their original values, and the single-removal identity bounds the step by its original $w_{p,i}$.
The triangle inequality gives the result and, after summing over the pixels of all target cameras, the bound $\sum_{i\in R} W_i$.

\section{Experimental protocol}
\label{sec:repro}

All methods reduce the same trained model of each scene without its photographs, and all renders are evaluated against held-out photographs.

\paragraph{Datasets and base models.}
We evaluate nine Mip-NeRF\,360 scenes, two Tanks\&Temples scenes and two Deep Blending scenes on the standard 3DGS test split.
Each scene has a 3DGS-MCMC model trained with gsplat and the official vanilla 3DGS model.
The 3DGS-MCMC comparison uses the retention ratios $\rho\in\{0.05,0.1,0.2,0.3,0.5\}$, and the vanilla comparison uses $\rho=0.1$.

\paragraph{Reduction setting.}
Unless stated otherwise, every method reduces each scene to the requested count with seed $0$, without photographs or fine-tuning.
LightGaussian, PUP\,3D-GS, REFINE and \method read the training camera poses and intrinsics as target cameras, while NanoGS and GHAP use the scene alone.
All $65$ \method runs on the 3DGS-MCMC bases reach their requested count.

\paragraph{Baselines.}
NanoGS and REFINE run from their released code and GHAP from a port of its released reducer.
LightGaussian and PUP\,3D-GS run as pruning scores on the shared gsplat renderer.
Each keeps the settings of its paper or released code, without fine-tuning, except that PUP\,3D-GS prunes in a single round and REFINE scores with at most $64$ target cameras.
Random subsampling keeps a uniform random subset, and opacity pruning keeps the primitives with the largest opacity.
GHAP fails a monotonicity check of its reducer on the 3DGS-MCMC base of \emph{stump}, so its 3DGS-MCMC means omit this scene.

\paragraph{Metrics and uncertainty.}
All methods render with gsplat's pinhole rasterizer on a black background, with output colors clamped to $[0,1]$.
We report PSNR, SSIM and LPIPS with VGG features, averaged over the test views of each scene and then over scenes with equal weight.
Paired intervals are $95\,\%$ percentile-bootstrap intervals of mean PSNR differences over the evaluated scenes, with $10{,}000$ resamples and bootstrap seed $0$.

\section{Detailed quantitative results}
\label{sec:supp:scenes}

The results below expand the comparison of \cref{sec:main} to every scene, retention ratio and base model, under the protocol of \cref{sec:repro}.
\Cref{sec:supp:perscene} reports per-scene results on 3DGS-MCMC bases at $10\,\%$ retention, \cref{sec:supp:rho} the mean PSNR of each dataset across retention ratios, \cref{sec:supp:vanilla} the same comparison on vanilla 3DGS bases, and \cref{sec:supp:stages} the quality after each stage of \method.

\subsection{Per-scene comparison with pruning and merging}
\label{sec:supp:perscene}
\Cref{tab:scenes-mip-outdoor,tab:scenes-mip-indoor,tab:scenes-tnt-db} break down the main comparison at $10\,\%$ retention by scene.
No single baseline family leads everywhere: NanoGS is the strongest baseline on ten scenes, REFINE on \emph{room}, and LightGaussian on \emph{train} and \emph{drjohnson}.
\method has the highest PSNR on $12$ of the $13$ scenes and exceeds every pruning baseline on all $13$, so combining the two operations helps on scenes of both kinds.
Its margin over the strongest baseline is largest on the indoor Mip-NeRF\,360 scenes, $1.3$ to $2.4$\,dB, and on both Deep Blending scenes it stays within $1.8$\,dB of the full model at a tenth of the primitives.

\method also has the highest SSIM and lowest LPIPS on every scene except \emph{train}.
On \emph{treehill}, the only scene where NanoGS has higher PSNR, \method still leads both metrics.
On \emph{train}, the pruning baselines keep higher SSIM and lower LPIPS, and \cref{tab:supp:stage-means} shows that Stage~II costs $3.8$\,dB of PSNR there, against $0.7$\,dB for Stage~I.
Over the $13$ scenes, the mean gain over NanoGS is $1.47$\,dB with a $95\,\%$ interval of $[0.97,2.00]$\,dB, and on the $12$ scenes that GHAP completes, the gain over GHAP is $5.29$\,dB with interval $[3.96,6.63]$\,dB.

\subsection{Quality across retention ratios}
\label{sec:supp:rho}
\Cref{fig:rho-datasets} splits the curves of \cref{fig:rho} by dataset.
\method stays above opacity pruning on every dataset at every retention ratio.
Paired over the $13$ scenes, its lead over NanoGS grows from a tie at $\rho=0.5$, where the survivor floor disables Stage~I, to $0.28$, $0.94$, $1.47$ and $1.56$\,dB at $\rho = 0.3$, $0.2$, $0.1$ and $0.05$, with \method ahead on $11$ to $13$ of the scenes at each of these ratios.
Deep Blending degrades least: down to $\rho=0.2$, \method loses $0.6$\,dB there, against $3.0$ and $2.6$\,dB on Mip-NeRF\,360 and Tanks\&Temples.

\begin{table*}[p]
\begin{minipage}{\textwidth}
\centering\scriptsize\setlength{\tabcolsep}{3pt}
  \captionof{table}{\textbf{Per-scene results on Mip-NeRF\,360, outdoor scenes} at $\rho = 0.1$ on 3DGS-MCMC bases.}
  \label{tab:scenes-mip-outdoor}
  \begin{tabular}{lccccccccccccccc}
    \toprule
    Method & \multicolumn{3}{c}{\emph{bicycle}} & \multicolumn{3}{c}{\emph{flowers}} & \multicolumn{3}{c}{\emph{garden}} & \multicolumn{3}{c}{\emph{stump}} & \multicolumn{3}{c}{\emph{treehill}} \\
    \cmidrule(lr){2-4} \cmidrule(lr){5-7} \cmidrule(lr){8-10} \cmidrule(lr){11-13} \cmidrule(lr){14-16}
     & PSNR$\uparrow$ & SSIM$\uparrow$ & LPIPS$\downarrow$ & PSNR$\uparrow$ & SSIM$\uparrow$ & LPIPS$\downarrow$ & PSNR$\uparrow$ & SSIM$\uparrow$ & LPIPS$\downarrow$ & PSNR$\uparrow$ & SSIM$\uparrow$ & LPIPS$\downarrow$ & PSNR$\uparrow$ & SSIM$\uparrow$ & LPIPS$\downarrow$ \\
    \midrule
    \textcolor{black!50}{Full model} & \textcolor{black!50}{26.00} & \textcolor{black!50}{0.801} & \textcolor{black!50}{0.182} & \textcolor{black!50}{22.28} & \textcolor{black!50}{0.653} & \textcolor{black!50}{0.311} & \textcolor{black!50}{28.19} & \textcolor{black!50}{0.881} & \textcolor{black!50}{0.107} & \textcolor{black!50}{27.30} & \textcolor{black!50}{0.808} & \textcolor{black!50}{0.204} & \textcolor{black!50}{23.41} & \textcolor{black!50}{0.671} & \textcolor{black!50}{0.308} \\
    \midrule
    Random & 13.03 & 0.262 & 0.560 & 11.20 & 0.190 & 0.615 & 10.95 & 0.247 & 0.550 & 14.75 & 0.270 & 0.568 & 12.86 & 0.266 & 0.622 \\
    Opacity & 15.49 & 0.397 & 0.496 & 14.89 & 0.323 & 0.533 & 17.02 & 0.540 & 0.396 & 17.34 & 0.401 & 0.515 & 16.40 & 0.348 & 0.616 \\
    PUP\,3D-GS~\cite{hanson2025pup} & 14.30 & 0.393 & 0.468 & 11.13 & 0.240 & 0.583 & 15.21 & 0.508 & \third{0.387} & 17.09 & \third{0.463} & \third{0.459} & 12.21 & 0.363 & 0.561 \\
    GHAP~\cite{wang2025ghap} & \third{18.30} & 0.433 & 0.518 & \third{16.52} & 0.332 & 0.578 & 16.39 & 0.417 & 0.484 & -- & -- & -- & 17.85 & 0.407 & 0.582 \\
    LightGaussian~\cite{fan2024lightgaussian} & 16.00 & 0.451 & \third{0.459} & 13.83 & 0.354 & 0.524 & 17.20 & 0.525 & \second{0.384} & 17.87 & 0.433 & 0.493 & \third{18.28} & \third{0.455} & \third{0.555} \\
    NanoGS~\cite{xiong2026nanogs} & \second{20.36} & \second{0.516} & \second{0.443} & \second{17.85} & \second{0.412} & \second{0.506} & \second{21.46} & \second{0.563} & 0.393 & \second{22.11} & \second{0.570} & \second{0.428} & \first{19.83} & \second{0.478} & \second{0.543} \\
    REFINE~\cite{chen2026refine} & 16.76 & \third{0.469} & 0.465 & 15.66 & \third{0.357} & \third{0.524} & \third{17.75} & \third{0.551} & 0.395 & \third{18.26} & 0.456 & 0.493 & 17.85 & 0.421 & 0.580 \\
    \midrule
    \method & \first{21.39} & \first{0.530} & \first{0.419} & \first{18.46} & \first{0.430} & \first{0.493} & \first{22.65} & \first{0.598} & \first{0.357} & \first{23.06} & \first{0.591} & \first{0.405} & \second{19.59} & \first{0.480} & \first{0.537} \\
    \bottomrule
  \end{tabular}
\par\medskip
  \centering\scriptsize\setlength{\tabcolsep}{3pt}
  \captionof{table}{\textbf{Per-scene results on Mip-NeRF\,360, indoor scenes} at $\rho = 0.1$ on 3DGS-MCMC bases.}
  \label{tab:scenes-mip-indoor}
  \begin{tabular}{lcccccccccccc}
    \toprule
    Method & \multicolumn{3}{c}{\emph{room}} & \multicolumn{3}{c}{\emph{counter}} & \multicolumn{3}{c}{\emph{kitchen}} & \multicolumn{3}{c}{\emph{bonsai}} \\
    \cmidrule(lr){2-4} \cmidrule(lr){5-7} \cmidrule(lr){8-10} \cmidrule(lr){11-13}
     & PSNR$\uparrow$ & SSIM$\uparrow$ & LPIPS$\downarrow$ & PSNR$\uparrow$ & SSIM$\uparrow$ & LPIPS$\downarrow$ & PSNR$\uparrow$ & SSIM$\uparrow$ & LPIPS$\downarrow$ & PSNR$\uparrow$ & SSIM$\uparrow$ & LPIPS$\downarrow$ \\
    \midrule
    \textcolor{black!50}{Full model} & \textcolor{black!50}{32.63} & \textcolor{black!50}{0.940} & \textcolor{black!50}{0.239} & \textcolor{black!50}{29.45} & \textcolor{black!50}{0.925} & \textcolor{black!50}{0.219} & \textcolor{black!50}{32.16} & \textcolor{black!50}{0.939} & \textcolor{black!50}{0.135} & \textcolor{black!50}{32.87} & \textcolor{black!50}{0.955} & \textcolor{black!50}{0.215} \\
    \midrule
    Random & 14.12 & 0.561 & 0.571 & 14.18 & 0.516 & 0.572 & 12.51 & 0.450 & 0.588 & 14.39 & 0.507 & 0.578 \\
    Opacity & \third{26.61} & \second{0.855} & \second{0.377} & 22.46 & 0.759 & \second{0.395} & 21.15 & 0.789 & 0.316 & 23.90 & 0.789 & \second{0.384} \\
    PUP\,3D-GS~\cite{hanson2025pup} & 15.66 & 0.672 & 0.462 & 13.57 & 0.530 & 0.501 & 11.98 & 0.510 & 0.423 & 12.10 & 0.460 & 0.539 \\
    GHAP~\cite{wang2025ghap} & 19.84 & 0.724 & 0.503 & 18.26 & 0.635 & 0.522 & 17.22 & 0.585 & 0.501 & 18.83 & 0.667 & 0.524 \\
    LightGaussian~\cite{fan2024lightgaussian} & 25.61 & 0.850 & 0.396 & \third{22.62} & \third{0.763} & 0.412 & 21.27 & \third{0.790} & \second{0.305} & 22.04 & 0.780 & 0.400 \\
    NanoGS~\cite{xiong2026nanogs} & 25.40 & 0.825 & 0.401 & \second{23.24} & \second{0.767} & 0.405 & \second{24.05} & 0.780 & 0.330 & \second{24.49} & \second{0.804} & 0.407 \\
    REFINE~\cite{chen2026refine} & \second{26.68} & \third{0.853} & \third{0.390} & 22.62 & 0.759 & \third{0.403} & \third{21.49} & \second{0.794} & \third{0.313} & \third{23.92} & \third{0.789} & \third{0.398} \\
    \midrule
    \method & \first{28.36} & \first{0.870} & \first{0.364} & \first{25.03} & \first{0.788} & \first{0.386} & \first{26.44} & \first{0.824} & \first{0.282} & \first{25.83} & \first{0.829} & \first{0.368} \\
    \bottomrule
  \end{tabular}
\par\medskip
  \centering\scriptsize\setlength{\tabcolsep}{3pt}
  \captionof{table}{\textbf{Per-scene results on Tanks\&Temples and Deep Blending} at $\rho = 0.1$ on 3DGS-MCMC bases.}
  \label{tab:scenes-tnt-db}
  \begin{tabular}{lcccccccccccc}
    \toprule
    Method & \multicolumn{3}{c}{\emph{train}} & \multicolumn{3}{c}{\emph{truck}} & \multicolumn{3}{c}{\emph{drjohnson}} & \multicolumn{3}{c}{\emph{playroom}} \\
    \cmidrule(lr){2-4} \cmidrule(lr){5-7} \cmidrule(lr){8-10} \cmidrule(lr){11-13}
     & PSNR$\uparrow$ & SSIM$\uparrow$ & LPIPS$\downarrow$ & PSNR$\uparrow$ & SSIM$\uparrow$ & LPIPS$\downarrow$ & PSNR$\uparrow$ & SSIM$\uparrow$ & LPIPS$\downarrow$ & PSNR$\uparrow$ & SSIM$\uparrow$ & LPIPS$\downarrow$ \\
    \midrule
    \textcolor{black!50}{Full model} & \textcolor{black!50}{22.39} & \textcolor{black!50}{0.832} & \textcolor{black!50}{0.221} & \textcolor{black!50}{26.39} & \textcolor{black!50}{0.898} & \textcolor{black!50}{0.126} & \textcolor{black!50}{29.12} & \textcolor{black!50}{0.910} & \textcolor{black!50}{0.314} & \textcolor{black!50}{29.20} & \textcolor{black!50}{0.911} & \textcolor{black!50}{0.309} \\
    \midrule
    Random & 10.93 & 0.359 & 0.606 & 12.13 & 0.441 & 0.545 & 14.89 & 0.647 & 0.588 & 12.22 & 0.630 & 0.596 \\
    Opacity & 16.84 & \third{0.607} & \third{0.450} & 20.27 & \third{0.727} & 0.353 & \third{25.55} & \third{0.840} & \third{0.414} & \third{26.02} & \third{0.863} & \third{0.389} \\
    PUP\,3D-GS~\cite{hanson2025pup} & 10.38 & 0.456 & 0.515 & 13.05 & 0.623 & 0.355 & 14.63 & 0.601 & 0.521 & 13.13 & 0.676 & 0.504 \\
    GHAP~\cite{wang2025ghap} & 14.36 & 0.466 & 0.559 & 16.06 & 0.567 & 0.478 & 23.07 & 0.793 & 0.495 & 22.59 & 0.814 & 0.464 \\
    LightGaussian~\cite{fan2024lightgaussian} & \second{17.73} & \first{0.643} & \first{0.418} & \third{20.32} & \second{0.733} & \second{0.327} & \second{25.61} & 0.838 & 0.427 & 24.95 & 0.852 & 0.417 \\
    NanoGS~\cite{xiong2026nanogs} & 15.89 & 0.566 & 0.497 & \second{20.77} & 0.725 & \third{0.348} & 24.21 & 0.830 & 0.439 & \second{27.06} & \second{0.873} & \second{0.387} \\
    REFINE~\cite{chen2026refine} & \third{17.60} & \second{0.624} & \second{0.442} & 19.98 & 0.717 & 0.355 & 25.49 & \second{0.845} & \second{0.412} & 25.90 & 0.859 & 0.402 \\
    \midrule
    \method & \first{17.83} & 0.601 & 0.459 & \first{22.45} & \first{0.761} & \first{0.312} & \first{27.34} & \first{0.867} & \first{0.386} & \first{27.41} & \first{0.879} & \first{0.375} \\
    \bottomrule
  \end{tabular}
\par\medskip
\centering
  \includegraphics[width=\linewidth]{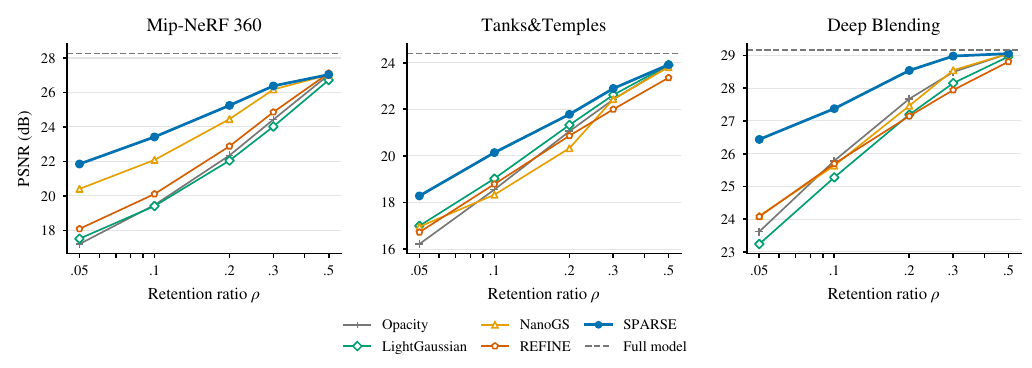}
  \captionof{figure}{\textbf{Quality across retention ratios.} Mean PSNR per dataset on 3DGS-MCMC bases for the methods of \cref{fig:rho}, without fine-tuning. The dashed line is the full model.}
  \label{fig:rho-datasets}
\end{minipage}
\end{table*}

\twocolumn[{
\begin{minipage}{\textwidth}
\centering
\renewcommand{\arraystretch}{0.94}
\setlength{\aboverulesep}{1pt}
\setlength{\belowrulesep}{1.4pt}
\centering\scriptsize\setlength{\tabcolsep}{3pt}
\captionof{table}{\textbf{Per-scene results on Mip-NeRF\,360, outdoor scenes} at $\rho=0.1$ on vanilla 3DGS bases.}
\label{tab:vanilla-mip-outdoor}
\begin{tabular}{lccccccccccccccc}
\toprule
Method & \multicolumn{3}{c}{\emph{bicycle}} & \multicolumn{3}{c}{\emph{flowers}} & \multicolumn{3}{c}{\emph{garden}} & \multicolumn{3}{c}{\emph{stump}} & \multicolumn{3}{c}{\emph{treehill}} \\
\cmidrule(lr){2-4} \cmidrule(lr){5-7} \cmidrule(lr){8-10} \cmidrule(lr){11-13} \cmidrule(lr){14-16}
 & PSNR$\uparrow$ & SSIM$\uparrow$ & LPIPS$\downarrow$ & PSNR$\uparrow$ & SSIM$\uparrow$ & LPIPS$\downarrow$ & PSNR$\uparrow$ & SSIM$\uparrow$ & LPIPS$\downarrow$ & PSNR$\uparrow$ & SSIM$\uparrow$ & LPIPS$\downarrow$ & PSNR$\uparrow$ & SSIM$\uparrow$ & LPIPS$\downarrow$ \\
\midrule
\textcolor{black!50}{Full model} & \textcolor{black!50}{24.60} & \textcolor{black!50}{0.736} & \textcolor{black!50}{0.247} & \textcolor{black!50}{21.65} & \textcolor{black!50}{0.609} & \textcolor{black!50}{0.365} & \textcolor{black!50}{26.12} & \textcolor{black!50}{0.818} & \textcolor{black!50}{0.140} & \textcolor{black!50}{26.58} & \textcolor{black!50}{0.769} & \textcolor{black!50}{0.249} & \textcolor{black!50}{22.41} & \textcolor{black!50}{0.632} & \textcolor{black!50}{0.371} \\
\midrule
Random & 12.40 & 0.189 & 0.589 & 10.01 & 0.142 & 0.657 & 11.23 & 0.185 & 0.590 & 14.45 & 0.205 & 0.599 & 12.12 & 0.195 & 0.639 \\
Opacity & 12.98 & 0.227 & 0.581 & 12.98 & 0.259 & 0.588 & 14.27 & 0.287 & 0.538 & 15.39 & 0.245 & 0.590 & 12.98 & 0.191 & 0.636 \\
PUP\,3D-GS & 18.07 & \second{0.499} & \second{0.421} & 13.28 & 0.380 & 0.516 & 17.60 & \second{0.523} & \second{0.362} & 20.95 & \first{0.607} & \first{0.376} & 13.97 & 0.429 & \second{0.538} \\
GHAP & 17.06 & 0.358 & 0.520 & 14.34 & 0.262 & 0.601 & 16.46 & 0.347 & 0.492 & 18.00 & 0.354 & 0.550 & 16.83 & 0.338 & 0.601 \\
LightGaussian & 17.84 & \third{0.498} & \first{0.417} & 17.07 & \second{0.424} & \second{0.488} & 17.65 & \third{0.519} & \first{0.350} & 18.85 & 0.494 & \third{0.450} & \third{18.64} & \first{0.503} & \first{0.504} \\
NanoGS & \second{20.29} & 0.459 & 0.479 & \second{17.69} & 0.368 & 0.544 & \second{21.25} & 0.499 & 0.426 & \second{21.22} & 0.473 & 0.502 & \second{19.24} & 0.429 & 0.589 \\
REFINE & \third{18.72} & \first{0.518} & \third{0.428} & \third{17.50} & \first{0.453} & \first{0.483} & \third{17.66} & 0.446 & 0.439 & \third{21.09} & \second{0.586} & \second{0.413} & 17.51 & \third{0.439} & \third{0.546} \\
\midrule
\method & \first{20.66} & 0.479 & 0.457 & \first{18.71} & \third{0.402} & \third{0.516} & \first{21.60} & \first{0.537} & \third{0.390} & \first{22.14} & \third{0.523} & 0.458 & \first{20.03} & \second{0.464} & 0.554 \\
\bottomrule
\end{tabular}
\par\smallskip
\centering\scriptsize\setlength{\tabcolsep}{3pt}
\captionof{table}{\textbf{Per-scene results on Mip-NeRF\,360, indoor scenes} at $\rho=0.1$ on vanilla 3DGS bases.}
\label{tab:vanilla-mip-indoor}
\begin{tabular}{lcccccccccccc}
\toprule
Method & \multicolumn{3}{c}{\emph{room}} & \multicolumn{3}{c}{\emph{counter}} & \multicolumn{3}{c}{\emph{kitchen}} & \multicolumn{3}{c}{\emph{bonsai}} \\
\cmidrule(lr){2-4} \cmidrule(lr){5-7} \cmidrule(lr){8-10} \cmidrule(lr){11-13}
 & PSNR$\uparrow$ & SSIM$\uparrow$ & LPIPS$\downarrow$ & PSNR$\uparrow$ & SSIM$\uparrow$ & LPIPS$\downarrow$ & PSNR$\uparrow$ & SSIM$\uparrow$ & LPIPS$\downarrow$ & PSNR$\uparrow$ & SSIM$\uparrow$ & LPIPS$\downarrow$ \\
\midrule
\textcolor{black!50}{Full model} & \textcolor{black!50}{31.32} & \textcolor{black!50}{0.922} & \textcolor{black!50}{0.278} & \textcolor{black!50}{28.84} & \textcolor{black!50}{0.909} & \textcolor{black!50}{0.248} & \textcolor{black!50}{30.03} & \textcolor{black!50}{0.917} & \textcolor{black!50}{0.151} & \textcolor{black!50}{31.98} & \textcolor{black!50}{0.944} & \textcolor{black!50}{0.242} \\
\midrule
Random & 14.25 & 0.464 & 0.597 & 13.64 & 0.393 & 0.591 & 11.39 & 0.307 & 0.604 & 13.25 & 0.366 & 0.604 \\
Opacity & 19.43 & 0.630 & 0.511 & 17.18 & 0.534 & 0.522 & 14.81 & 0.469 & 0.510 & 18.34 & 0.552 & 0.518 \\
PUP\,3D-GS & 19.85 & 0.749 & \third{0.434} & 14.51 & 0.588 & 0.467 & 12.60 & 0.491 & 0.431 & 12.37 & 0.500 & 0.516 \\
GHAP & 20.41 & 0.669 & 0.525 & 18.32 & 0.582 & 0.528 & 16.83 & 0.486 & 0.527 & 18.56 & 0.604 & 0.542 \\
LightGaussian & \third{24.58} & \first{0.842} & \first{0.378} & \third{21.89} & \second{0.763} & \first{0.397} & \third{18.42} & \second{0.721} & \first{0.316} & 20.70 & \third{0.757} & \first{0.416} \\
NanoGS & \second{26.27} & \third{0.809} & 0.441 & \second{23.44} & \third{0.742} & \third{0.441} & \second{23.54} & \third{0.717} & \third{0.394} & \second{24.75} & \second{0.777} & \third{0.442} \\
REFINE & 20.59 & 0.737 & 0.490 & 19.39 & 0.655 & 0.487 & 15.20 & 0.555 & 0.482 & \third{20.82} & 0.702 & 0.459 \\
\midrule
\method & \first{27.39} & \second{0.833} & \second{0.403} & \first{24.30} & \first{0.769} & \second{0.408} & \first{24.16} & \first{0.766} & \second{0.341} & \first{24.86} & \first{0.785} & \second{0.417} \\
\bottomrule
\end{tabular}
\par\smallskip
\centering\scriptsize\setlength{\tabcolsep}{3pt}
\captionof{table}{\textbf{Per-scene results on Tanks\&Temples and Deep Blending} at $\rho=0.1$ on vanilla 3DGS bases.}
\label{tab:vanilla-tnt-db}
\begin{tabular}{lcccccccccccc}
\toprule
Method & \multicolumn{3}{c}{\emph{train}} & \multicolumn{3}{c}{\emph{truck}} & \multicolumn{3}{c}{\emph{drjohnson}} & \multicolumn{3}{c}{\emph{playroom}} \\
\cmidrule(lr){2-4} \cmidrule(lr){5-7} \cmidrule(lr){8-10} \cmidrule(lr){11-13}
 & PSNR$\uparrow$ & SSIM$\uparrow$ & LPIPS$\downarrow$ & PSNR$\uparrow$ & SSIM$\uparrow$ & LPIPS$\downarrow$ & PSNR$\uparrow$ & SSIM$\uparrow$ & LPIPS$\downarrow$ & PSNR$\uparrow$ & SSIM$\uparrow$ & LPIPS$\downarrow$ \\
\midrule
\textcolor{black!50}{Full model} & \textcolor{black!50}{21.29} & \textcolor{black!50}{0.793} & \textcolor{black!50}{0.264} & \textcolor{black!50}{24.97} & \textcolor{black!50}{0.872} & \textcolor{black!50}{0.184} & \textcolor{black!50}{28.95} & \textcolor{black!50}{0.898} & \textcolor{black!50}{0.322} & \textcolor{black!50}{30.08} & \textcolor{black!50}{0.906} & \textcolor{black!50}{0.316} \\
\midrule
Random & 9.99 & 0.288 & 0.615 & 9.88 & 0.265 & 0.585 & 13.77 & 0.416 & 0.617 & 11.45 & 0.472 & 0.642 \\
Opacity & 13.39 & 0.435 & 0.539 & 14.44 & 0.458 & 0.485 & 18.52 & 0.600 & 0.537 & 17.31 & 0.638 & 0.545 \\
PUP\,3D-GS & 11.07 & 0.452 & 0.531 & 15.44 & \third{0.703} & \second{0.318} & 17.46 & 0.680 & 0.505 & 20.00 & 0.773 & 0.457 \\
GHAP & 14.73 & 0.461 & 0.543 & 16.16 & 0.501 & 0.492 & 21.43 & 0.712 & 0.537 & 21.98 & 0.750 & 0.506 \\
LightGaussian & \second{17.07} & \first{0.599} & \first{0.444} & \second{18.96} & \first{0.741} & \first{0.301} & \third{24.84} & \second{0.822} & \first{0.418} & \third{24.90} & \third{0.841} & \second{0.406} \\
NanoGS & \third{16.12} & \third{0.561} & \third{0.501} & \third{18.80} & 0.648 & 0.436 & \second{25.31} & \third{0.818} & 0.476 & \second{27.02} & \second{0.852} & \third{0.433} \\
REFINE & 15.99 & 0.536 & 0.514 & 16.99 & 0.691 & \third{0.350} & 22.93 & 0.770 & \third{0.467} & 23.36 & 0.792 & 0.467 \\
\midrule
\method & \first{17.85} & \second{0.594} & \second{0.469} & \first{20.99} & \second{0.708} & 0.375 & \first{26.48} & \first{0.839} & \second{0.429} & \first{27.84} & \first{0.864} & \first{0.402} \\
\bottomrule
\end{tabular}
\par\smallskip
\begin{minipage}[t]{0.64\linewidth}
\centering
\captionof{table}{\textbf{Vanilla 3DGS bases.} Training-free reduction to $\rho=0.1$ of the official models. Values average scenes within each dataset. The full model is not ranked.}
\label{tab:vanilla}
\scriptsize
\setlength{\tabcolsep}{2pt}
\begin{tabular}{@{}lccc@{\hspace{5pt}}ccc@{\hspace{5pt}}ccc@{}}
\toprule
& \multicolumn{3}{c}{Mip-NeRF\,360} & \multicolumn{3}{c}{Tanks\&Temples} & \multicolumn{3}{c}{Deep Blending} \\
\cmidrule(r{5pt}){2-4} \cmidrule(r{5pt}){5-7} \cmidrule{8-10}
Method & PSNR$\uparrow$ & SSIM$\uparrow$ & LPIPS$\downarrow$ & PSNR$\uparrow$ & SSIM$\uparrow$ & LPIPS$\downarrow$ & PSNR$\uparrow$ & SSIM$\uparrow$ & LPIPS$\downarrow$ \\
\midrule
\textcolor{black!50}{Full model} & \textcolor{black!50}{27.06} & \textcolor{black!50}{0.806} & \textcolor{black!50}{0.255} & \textcolor{black!50}{23.13} & \textcolor{black!50}{0.833} & \textcolor{black!50}{0.224} & \textcolor{black!50}{29.52} & \textcolor{black!50}{0.902} & \textcolor{black!50}{0.319} \\
\midrule
Random & 12.53 & 0.272 & 0.608 & 9.94 & 0.277 & 0.600 & 12.61 & 0.444 & 0.630 \\
Opacity & 15.37 & 0.377 & 0.555 & 13.92 & 0.447 & 0.512 & 17.92 & 0.619 & 0.541 \\
PUP\,3D-GS & 15.91 & 0.530 & \third{0.451} & 13.26 & 0.578 & \third{0.425} & 18.73 & 0.727 & 0.481 \\
GHAP & 17.42 & 0.444 & 0.543 & 15.45 & 0.481 & 0.518 & 21.71 & 0.731 & 0.521 \\
LightGaussian & \third{19.52} & \second{0.613} & \first{0.413} & \second{18.02} & \first{0.670} & \first{0.373} & \third{24.87} & \third{0.831} & \first{0.412} \\
NanoGS & \second{21.97} & \third{0.586} & 0.473 & \third{17.46} & 0.605 & 0.469 & \second{26.17} & \second{0.835} & \third{0.454} \\
REFINE & 18.72 & 0.566 & 0.470 & 16.49 & \third{0.614} & 0.432 & 23.14 & 0.781 & 0.467 \\
\midrule
\method & \first{22.65} & \first{0.617} & \second{0.438} & \first{19.42} & \second{0.651} & \second{0.422} & \first{27.16} & \first{0.852} & \second{0.416} \\
\bottomrule
\end{tabular}
\end{minipage}\hfill
\begin{minipage}[t]{0.34\linewidth}
\centering
\captionof{table}{\textbf{Stage-wise PSNR} (dB) of \method on six 3DGS-MCMC scenes at $\rho=0.1$. $K/N$ is the share kept by Stage~I.}
\label{tab:supp:stage-means}
\scriptsize
\begin{tabular*}{\linewidth}{@{\extracolsep{\fill}}lrrrr@{}}
\toprule
Scene & $K/N$ & \textcolor{black!50}{Full} & Stage I & Final \\
\midrule
garden & 53.1\% & \textcolor{black!50}{28.19} & 26.38 & 22.65 \\
room & 31.0\% & \textcolor{black!50}{32.63} & 29.67 & 28.36 \\
counter & 44.6\% & \textcolor{black!50}{29.45} & 28.01 & 25.03 \\
train & 41.4\% & \textcolor{black!50}{22.39} & 21.65 & 17.83 \\
truck & 39.0\% & \textcolor{black!50}{26.39} & 25.18 & 22.45 \\
playroom & 30.0\% & \textcolor{black!50}{29.20} & 28.10 & 27.41 \\
\bottomrule
\end{tabular*}
\end{minipage}
\end{minipage}
\par\medskip
}]
\subsection{Vanilla 3DGS bases}
\label{sec:supp:vanilla}
On the official vanilla 3DGS models, \method has the highest PSNR on all $13$ scenes, against $12$ of $13$ on the 3DGS-MCMC bases, and leads the strongest baseline of each dataset by $0.7$ to $1.4$\,dB, as \cref{tab:vanilla-mip-outdoor,tab:vanilla-mip-indoor,tab:vanilla-tnt-db,tab:vanilla} show.
The ranking of the baselines changes with the base model: opacity pruning falls from $19.47$ to $15.37$\,dB on Mip-NeRF\,360, while LightGaussian stays at $19.5$\,dB.
This matches the observation in \cref{sec:main} that the advantage of the baselines over opacity pruning depends on the base representation.

\subsection{Quality after each stage}
\label{sec:supp:stages}

\Cref{tab:supp:stage-means} traces PSNR through both stages, averaged over held-out views.
The coverage rule hands over a different share on each scene, from the floor of $30\,\%$ on \emph{playroom} to $53\,\%$ on \emph{garden}, and the cost of Stage~II tends to grow with the share it must merge.
With the smallest handovers, \emph{playroom} and \emph{room} lose $0.7$ and $1.3$\,dB in Stage~II, while \emph{garden}, \emph{counter} and \emph{train} lose $3.0$ to $3.8$\,dB.
From $0.3\,N$ to $0.1\,N$, merging costs $1.2$\,dB on average against $4.2$\,dB for continued pruning, as \cref{sec:ablation} reports.

\clearpage
\begin{figure*}[p]
\section{Additional qualitative results}
\label{sec:supp:qualitative}
\begin{minipage}{\textwidth}
\centering
  \includegraphics[width=\linewidth,height=.91\textheight,keepaspectratio]{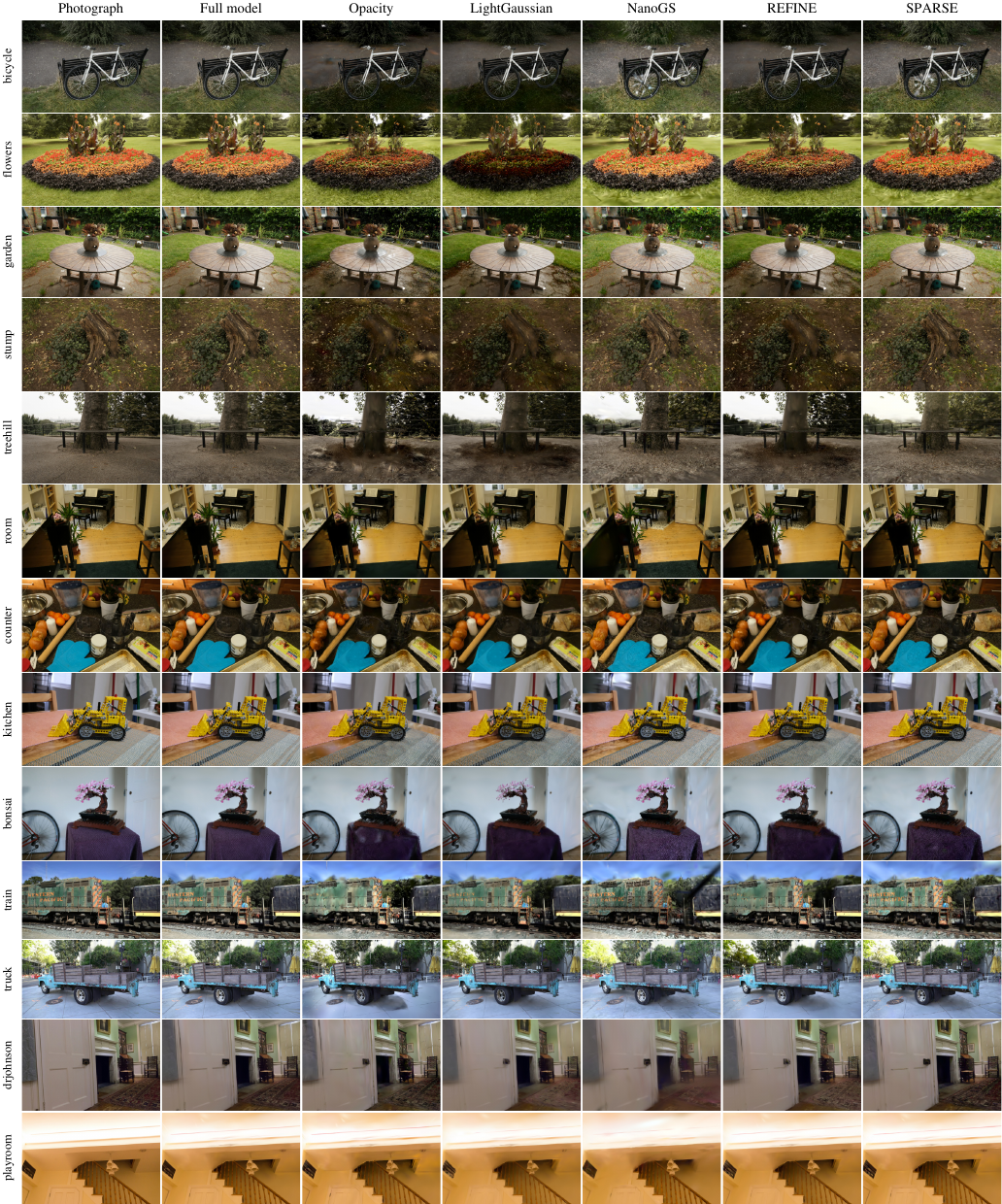}
  \caption{\textbf{Full-view comparisons at $10\,\%$ retention.} All $13$ scenes on 3DGS-MCMC bases. Each row uses the test view closest to the median PSNR of \method.}
  \label{fig:supp:qualitative}
\end{minipage}
\end{figure*}
\twocolumn[{
\begin{minipage}{\textwidth}
\centering
  \includegraphics[width=\linewidth]{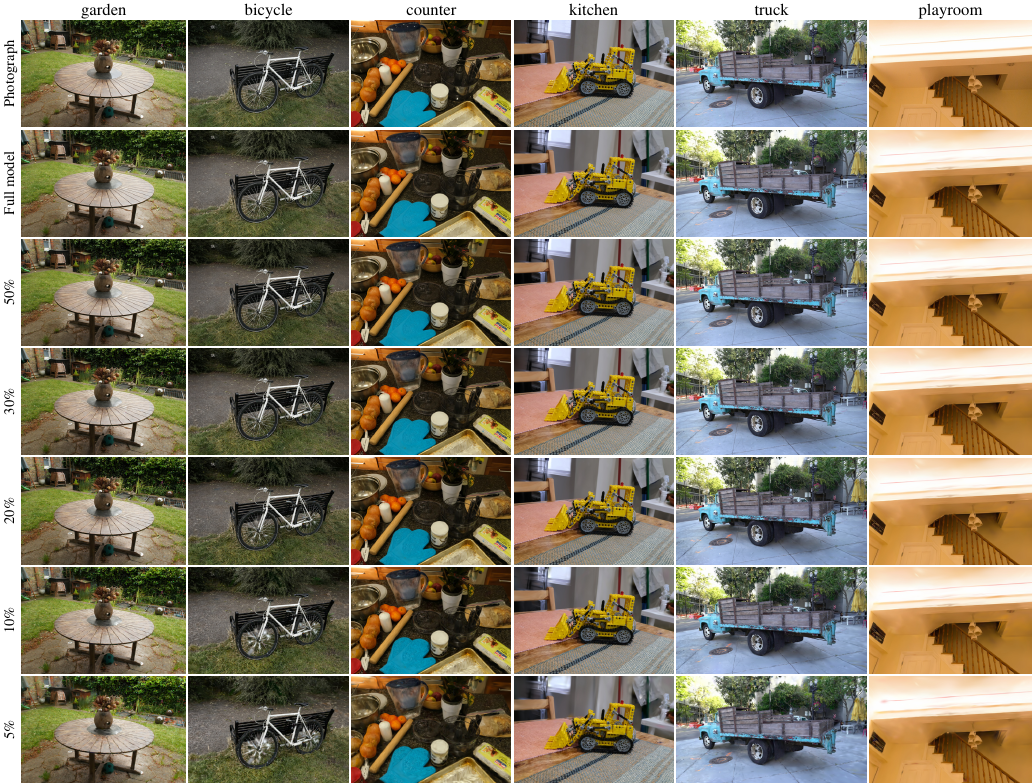}
  \captionof{figure}{\textbf{Reconstruction across primitive budgets.} Each column shows one held-out view, the one closest to the scene's median test-view PSNR at $10\,\%$ retention. The rows show the photograph, the full 3DGS-MCMC reconstruction, and \method retaining $50$, $30$, $20$, $10$, and $5\,\%$ of the original primitives.}
  \label{fig:supp:budgets}
\end{minipage}
}]
\Cref{fig:supp:qualitative} compares \method with the four strongest baselines on all $13$ scenes at $10\,\%$ retention, and \cref{fig:supp:budgets} follows \method across retention ratios on six scenes.
Both figures show, for each scene, the held-out view closest to the median PSNR of \method rather than a selected view.

\paragraph{Full-view method comparisons.}
\Cref{fig:supp:qualitative} places the four strongest baselines and \method beside the photograph and the full model on all $13$ scenes, which separates detail lost in reduction from errors present before it.
The two families fail differently.
The pruning baselines lose color and texture in dense vegetation: LightGaussian darkens the flower bed of \emph{flowers}, and opacity pruning, LightGaussian and REFINE erase most of the ivy on \emph{stump} and blotch the ground of \emph{treehill}.
NanoGS keeps these regions but leaves a dark streak across \emph{train} and blurs the back room of \emph{drjohnson}.
\method shows neither failure in these views.

\paragraph{Quality across primitive budgets.}
\Cref{fig:supp:budgets} follows one held-out view of six scenes as the budget shrinks.
Down to $20\,\%$, the changes are subtle at this scale.
At $10$ and $5\,\%$, fine texture fades, such as the slats of the table in \emph{garden} and the foliage behind \emph{truck}, while object outlines remain, such as the bicycle frame, the bulldozer in \emph{kitchen} and the staircase in \emph{playroom}.
This progression matches \cref{tab:rule}, where each step below $20\,\%$ costs $0.9$ to $1.9$\,dB per dataset, against at most $1.1$\,dB per step above it.
All budgets come from the same trained scene, reduced once per ratio without images or retraining, so one model serves every budget in the figure.

\twocolumn[{
\section{Removal error and merge ordering}
\label{sec:supp:analysis}
\begin{minipage}{\textwidth}
\centering
  \begin{minipage}[t]{0.485\linewidth}
    \captionof{table}{\textbf{Merge-cost diagnostic} on $300$ random $16$-nearest-neighbor pairs per scene. Each pair is merged alone, and its error is the summed squared pixel change over $20$ cameras. The KL-based score is the NanoGS estimate with its spherical-harmonics (SH) penalty. The second group divides the median error of the cheapest $30\,\%$ of pairs by the median of all pairs.}
    \label{tab:diagnostic}
    \small
    \setlength{\tabcolsep}{3pt}
    \begin{tabular*}{\linewidth}{@{\extracolsep{\fill}}lcc@{}}
      \toprule
      Quantity & train & room \\
      \midrule
      \tabgroup{3}{Pair cost vs.\ squared image error of the merge, Spearman}
      Gauss--Newton cost, \cref{eq:gn-cost}   & $-$0.01 & 0.00 \\
      KL-based score (NanoGS)                 & 0.15 & 0.27 \\
      Symmetric KL of the pair                & 0.02 & $-$0.01 \\
      Squared center distance                 & $-$0.14 & $-$0.15 \\
      \tabgroup{3}{Cheapest $30\,\%$: median squared image error, relative}
      Gauss--Newton cost                      & 1.28 & 0.69 \\
      KL-based score                          & 0.48 & 0.17 \\
      Symmetric KL of the pair                & 0.43 & 0.71 \\
      Squared center distance                 & 1.47 & 1.42 \\
      \tabgroup{3}{Displacement control, Spearman}
      Error of the displacement vs.\ merge error & 0.72 & 0.73 \\
      Gauss--Newton cost vs.\ displacement    & 0.10 & 0.12 \\
      \tabgroup{3}{Removal control: block vs.\ single-removal error, Spearman}
      Trace of the Gauss--Newton block        & 0.73 & 0.79 \\
      Log-determinant of the block            & 0.78 & 0.80 \\
      \bottomrule
    \end{tabular*}
  \end{minipage}\hfill
  \begin{minipage}[t]{0.485\linewidth}
    \captionof{table}{\textbf{Merge-cost diagnostic by displacement.} Spearman correlation of each cost with the summed squared image error of the merge or of the displacement alone, within bins of the larger member's displacement to the merged center. Each bin holds $75$ pairs under the protocol of \cref{tab:diagnostic}. GN is the Gauss--Newton cost.}
    \label{tab:stratified}
    \small
    \setlength{\tabcolsep}{3pt}
    \begin{tabular*}{\linewidth}{@{\extracolsep{\fill}}lcccc@{}}
      \toprule
      Displacement in widths & $< 0.3$ & $0.3$--$0.5$ & $0.5$--$1$ & $\ge 1$ \\
      \midrule
      \tabgroup{5}{train}
      GN cost vs.\ merge        & 0.30 & 0.09 & 0.13 & $-$0.21 \\
      GN cost vs.\ displacement & 0.45 & 0.24 & 0.22 & $-$0.01 \\
      KL-based vs.\ merge      & 0.47 & 0.31 & 0.28 & 0.17 \\
      \tabgroup{5}{room}
      GN cost vs.\ merge        & 0.17 & 0.30 & 0.03 & $-$0.12 \\
      GN cost vs.\ displacement & 0.31 & 0.40 & 0.23 & 0.02 \\
      KL-based vs.\ merge      & 0.15 & 0.39 & 0.09 & 0.23 \\
      \bottomrule
    \end{tabular*}
  \end{minipage}
\end{minipage}
}]

These diagnostics expand the merge analysis of \cref{sec:lemma-exp}, which states that a linearized renderer predicts single removals but fails to rank merges.
On \emph{train} and \emph{room}, a Gauss--Newton cost built from the same second-order expansion of the rendered image that PUP\,3D-GS uses for pruning ranks single removals well but has near-zero rank correlation with the rendered error of merges, as \cref{tab:diagnostic} shows.
The displacement experiment below tests how well the same score ranks moves of different sizes.

\paragraph{Linearized merge cost.}
Each of $300$ random $16$-nearest-neighbor pairs per scene is merged alone and scored by its summed squared pixel change over $20$ cameras.
For the geometry $\theta_i = (\mu_i, \log s_i, r_i) \in \mathbb{R}^{10}$ of primitive $i$, a first-order expansion of the renderer predicts that a move by $\delta$ changes the target images by $\sum_p \|J_{p,i}\delta\|^2 = \delta^\top H_i\,\delta$ in squared error, with $J_{p,i} = \partial C_p/\partial\theta_i$ and the Gauss--Newton block $H_i = \sum_p J_{p,i}^\top J_{p,i}$.
For a common geometry $\theta$, we sum the two regularized displacement costs~\cite{zhang2023ctd},
\begin{equation*}
Q_{ij}(\theta) = \|\theta-\theta_i\|_{\bar H_i}^2 + \|\theta-\theta_j\|_{\bar H_j}^2,
\end{equation*}
where $\|x\|_H^2=x^\top Hx$ and $\bar H_i=H_i+\tfrac{\lambda}{2}I$. This approximation omits the cross term between the two primitives.
We compute the unconstrained minimizer of $Q_{ij}$ and clip each coordinate to the interval between the two input values, expanded at each end by half its width.
For this clipped geometry $\hat\theta$, the score used in \cref{tab:diagnostic,tab:stratified} is
\begin{equation}
D_{\mathrm{GN}}(i,j) = Q_{ij}(\hat\theta).
\label{eq:gn-cost}
\end{equation}
On \emph{train} and \emph{room}, $D_{\mathrm{GN}}$ has near-zero rank correlation with the merge error, $-0.01$ and $0.00$, although the trace of $H_i$ correlates with single-removal error at $0.73$ and $0.79$.

\begin{figure}[!htbp]
\centering\includegraphics{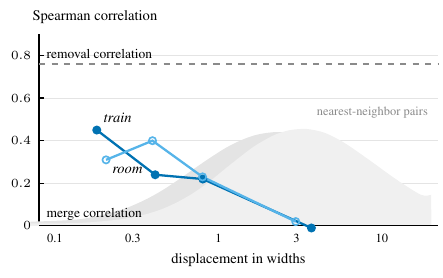}
\caption{\textbf{Gauss--Newton cost by displacement.} Rank correlation with the summed squared image error of moving both members to $\hat\theta$ without merging them, on \emph{train} (blue, filled) and \emph{room} (light blue, open). Each marker represents $75$ pairs, binned by displacement to the moment-matched center in units of primitive width. The dashed line gives the mean single-removal correlation of the two scenes, and the solid line their mean overall merge correlation. The background shows the displacement distribution of all nearest-neighbor pairs, \emph{train} light and \emph{room} dark.}\label{fig:gn}
\end{figure}

\begin{figure*}[tp]
\centering\includegraphics{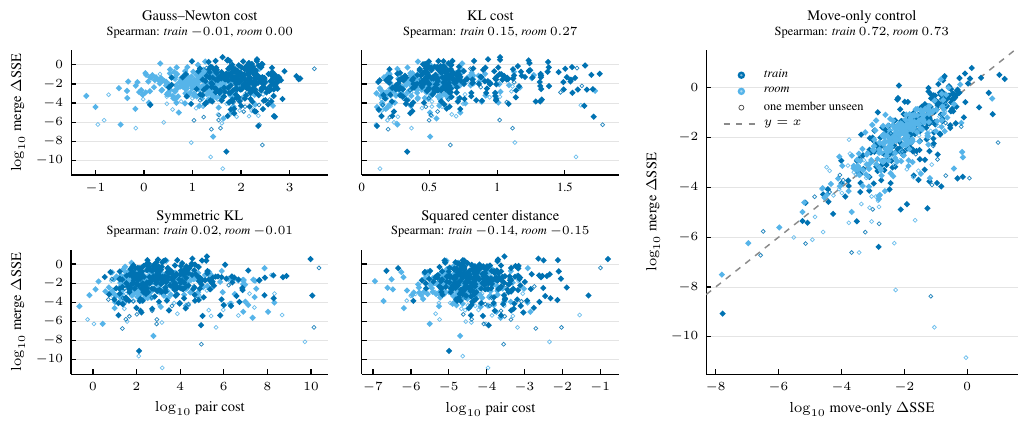}
\caption{\textbf{Merge-cost scatter plots} for the pairs of \cref{tab:diagnostic} on \emph{train} (blue) and \emph{room} (light blue), with the Spearman correlation per scene. The four left panels plot pair cost against merge error, and the right panel plots displacement error against merge error. Open circles mark pairs with one unseen member.}\label{fig:diagnostic}
\end{figure*}

\paragraph{Displacement.}
A merge moves both members to a common geometry and replaces the two by one primitive, and $D_{\mathrm{GN}}$ models only the move.
To test whether the linearization fails on the move or only on the replacement, we move both members to $\hat\theta$ and render them as two primitives, which isolates the displacement.
The squared image error of this move tracks the merge error, at $0.72$ on \emph{train} and $0.73$ on \emph{room}, but $D_{\mathrm{GN}}$ ranks even these moves weakly, at $0.10$ and $0.12$.
The score thus ranks displacement errors poorly even when both primitives are retained.
\Cref{tab:stratified} bins the pairs by the larger of the two members' displacements, in units of primitive width.
Below half a width, the Gauss--Newton cost correlates more strongly with the displacement error than for moves of one width or more, and \cref{fig:gn} shows that $75$ to $86\,\%$ of the nearest-neighbor pairs on both scenes are displaced by more than one width.

\paragraph{Other pair scores and sensitivity.}
The KL-based score of NanoGS also ranks pairs weakly, at $0.15$ and $0.27$, but its cheapest $30\,\%$ of pairs have median error $0.48$ and $0.17$ times the overall median, as \cref{tab:diagnostic,fig:diagnostic} show.
Center distance, the order of \method, ranks these isolated merges worst, with ratios of $1.47$ and $1.42$, yet gives the highest PSNR among the orders of \cref{tab:pair-order}.
A reduction pass merges most survivors, so the order decides which partner each primitive receives rather than whether it is merged, and the error of one merge in isolation does not measure this choice.
We estimate the blocks with Rademacher probes and align the signs of the two quaternions before computing the score.
A merge-only reduction at $\rho = 0.1$ ordered by this cost uses blocks from $50$ training cameras with eight probes per camera and a ridge of $10^{-3}$ times the mean diagonal entry.
On \emph{room}, using all $263$ views and $16$ probes raises PSNR only from $21.65$ to $21.75$\,dB, and removing unseen primitives first or adding a KL geometry term gives $21.62$ and $21.71$\,dB, all far below the $25.40$\,dB of the same merge ordered by the KL-based score of NanoGS.

\section{Ablations of pruning and merging}
\label{sec:supp:ablation}

The ablations below extend \cref{sec:ablation} to three design questions: whether the stages must run in this order, how the handover between them should be set, and which components of each stage matter.
\Cref{sec:supp:order} reverses the order at a matched budget, \cref{sec:supp:prune} compares handover rules on each dataset and measures the coverage they achieve, and \cref{sec:supp:components} changes one component at a time.

\begin{table}[!htb]
  \centering
  \caption{\textbf{Stage composition at a fixed output budget.} Mean over $13$ 3DGS-MCMC scenes at $\rho=0.1$. Both combined variants hand over at the count of the coverage rule.}
  \label{tab:supp:stage-order}
  \small
  \begin{tabular*}{\linewidth}{@{\extracolsep{\fill}}lccc@{}}
    \toprule
    Stages & PSNR$\uparrow$ & SSIM$\uparrow$ & LPIPS$\downarrow$ \\
    \midrule
    Prune only & 20.26 & 0.651 & 0.424 \\
    Merge only & \second{22.58} & \second{0.671} & \third{0.423} \\
    Merge, then prune & \third{21.03} & \third{0.667} & \second{0.408} \\
    Prune, then merge & \first{23.53} & \first{0.696} & \first{0.396} \\
    \bottomrule
  \end{tabular*}
\end{table}
\begin{table*}[tp]
  \centering
  \caption{\textbf{Fixed prune factors and threshold rules across ratios.} PSNR per dataset. Stage I keeps $\kappa\rho N$ primitives for a fixed $\kappa$, a count set by the median positive $W_i$ (median), or the count of $95\,\%$ blending-weight coverage with the $3\rho N$ floor (coverage, \method). Each selects by $S_i$. At $\rho \ge 0.2$ the floor is active and the coverage rule equals $\kappa = 3$.}
  \label{tab:rule}
  \footnotesize
  \setlength{\tabcolsep}{3pt}
  \begin{tabular}{@{}lcccc@{\hspace{8pt}}cccc@{\hspace{8pt}}cccc@{}}
    \toprule
    & \multicolumn{4}{c}{Mip-NeRF\,360} & \multicolumn{4}{c}{Tanks\&Temples} & \multicolumn{4}{c}{Deep Blending} \\
    \cmidrule(r{8pt}){2-5} \cmidrule(r{8pt}){6-9} \cmidrule{10-13}
    $\rho$ & $\kappa = 3$ & $\kappa = 5$ & median & coverage & $\kappa = 3$ & $\kappa = 5$ & median & coverage & $\kappa = 3$ & $\kappa = 5$ & median & coverage \\
    \midrule
    0.5  & 27.04 & --    & --    & 27.04 & 23.92 & --    & --    & 23.92 & 29.06 & --    & --    & 29.06 \\
    0.3  & 26.38 & --    & --    & 26.38 & 22.90 & --    & --    & 22.90 & 28.98 & --    & --    & 28.98 \\
    0.2  & 25.25 & 24.77 & 24.83 & 25.25 & 21.79 & 21.04 & 21.49 & 21.79 & 28.54 & 28.20 & 27.80 & 28.54 \\
    0.1  & 22.95 & 23.48 & 23.58 & 23.42 & 20.34 & 19.52 & 19.57 & 20.14 & 27.38 & 27.14 & 27.41 & 27.38 \\
    0.05 & 20.62 & 21.72 & 21.77 & 21.85 & 18.60 & 18.75 & 17.85 & 18.28 & 25.77 & 26.46 & 25.73 & 26.44 \\
    \bottomrule
  \end{tabular}
\end{table*}

\subsection{Stage composition and order at a matched budget}
\label{sec:supp:order}
\Cref{tab:supp:stage-order} adds the reversed order to the stage comparison of \cref{tab:stages} on all $13$ scenes at $10\,\%$ retention.
Both orders use the same scene-specific handover count, so reversing them changes how many primitives each stage removes. The reversed order recomputes the blending weights after merging.
Pruning first gives $23.53$\,dB, $2.50$\,dB above merging first, and wins on $12$ of the $13$ scenes with a paired interval of $1.50$ to $3.54$\,dB; the reverse order is ahead only on \emph{train}, by $0.29$\,dB.
Merging first even falls $1.55$\,dB below merging alone.
This is consistent with the two principles of \cref{sec:lemma}: pruning first leaves the merge budget to visible neighbors, whereas merging first spends it on primitives that pruning would have removed.

\subsection{Handover and achieved coverage}
\label{sec:supp:prune}
\Cref{tab:rule} compares the coverage handover of \cref{sec:prune} with fixed handovers at $\kappa\rho N$ and with a count set by the median positive weight.
The best fixed factor depends on both dataset and budget: at $\rho=0.1$, raising $\kappa$ from $3$ to $5$ gains $0.5$\,dB on Mip-NeRF\,360 but loses $0.8$\,dB on Tanks\&Temples, while at $\rho=0.05$ it gains on all three datasets.
The median rule is best at $\rho=0.1$ on Mip-NeRF\,360 and Deep Blending but worst at $\rho=0.05$ on Tanks\&Temples and Deep Blending.
Across the nine settings with $\rho\le0.2$, the coverage rule is never the worst and stays within $0.5$\,dB of the best, so one setting serves every dataset and budget.
Below $\rho=0.2$ it adapts the count to each scene, and from $\rho=0.2$ on, the survivor floor of $3\rho N$ sets it; removing the floor at $\rho=0.2$ lowers mean PSNR by $0.65$\,dB.
Because $S_i$ rather than $W_i$ selects the survivors, the retained share of blending weight deviates slightly from the $95\,\%$ target, lying between $94.5$ and $96.2\,\%$ for $\rho\le0.1$, as \cref{tab:coverage-audit} shows.

\begin{table}[!htb]
  \centering
  \caption{\textbf{Achieved blending-weight coverage after Stage I.} Retained share in percent over $13$ scenes. The target used to derive the count is $95\,\%$. Selection is by $S_i$ with the survivor floor.}
  \label{tab:coverage-audit}
  \small
  \begin{tabular*}{\columnwidth}{@{\extracolsep{\fill}}ccccc@{}}
    \toprule
    $\rho$ & Minimum & Median & Maximum & Below $95\,\%$ \\
    \midrule
    $0.05$ & $94.46$ & $94.62$ & $94.83$ & $13/13$ \\
    $0.10$ & $94.46$ & $94.67$ & $96.19$ & $11/13$ \\
    $0.20$ & $96.23$ & $97.78$ & $99.71$ & $0/13$ \\
    $0.30$ & $99.81$ & $99.96$ & $100.00$ & $0/13$ \\
    $0.50$ & $100.00$ & $100.00$ & $100.00$ & $0/13$ \\
    \bottomrule
  \end{tabular*}
\end{table}

\subsection{Pruning score, pair order, and replacement}
\label{sec:supp:components}
\Cref{tab:ablation} changes one component of \method at a time on five 3DGS-MCMC scenes with the handover fixed at $\kappa=3$, where \method reaches $24.45$\,dB and its coverage rule $24.70$\,dB.
Over three training seeds of the base models, this configuration varies by only $0.02$\,dB.
The merge operator matters most.
Setting opacity from the target mass, clipped to one, gives only $17.53$\,dB, which supports the bounded opacity of \cref{eq:over} despite its mass discrepancy, and removing the spread terms of \cref{eq:mm-cov} or copying the SH coefficients of the heavier member costs $0.3$ to $0.4$\,dB.
Among pair orders, center distance is $0.46$\,dB above the KL-based score of NanoGS and $1.75$\,dB above random order, and a scaled color term adds $0.13$\,dB.
Repeating Stage~I in three rounds with recomputed weights leaves PSNR unchanged.

\begin{table}[!htb]
  \centering
  \caption{\textbf{Ablation} at $\rho = 0.1$ on \emph{train}, \emph{room}, \emph{bonsai}, \emph{counter} and \emph{kitchen}, one component of the $\kappa = 3$ method changed per row. Over three training seeds of the base models, the $\kappa = 3$ method reaches $24.45 \pm 0.02$\,dB, merging alone with the KL order $22.60 \pm 0.02$\,dB, and pruning alone $21.87 \pm 0.05$\,dB. The color term is the squared SH distance of the pair, scaled to the median center distance of each scene.}
  \label{tab:ablation}
  \footnotesize
  \setlength{\tabcolsep}{3pt}
  \begin{tabular}{@{}lccc@{}}
    \toprule
    Variant & PSNR$\uparrow$ & SSIM$\uparrow$ & LPIPS$\downarrow$ \\
    \midrule
    \method (coverage rule)                & 24.70 & 0.782 & 0.372 \\
    Fixed handover ($\kappa = 3$)              & 24.45 & 0.784 & 0.370 \\
    \tabgroup{4}{Stage II, pair order}
    KL-based score (NanoGS)                 & 23.99 & 0.783 & 0.372 \\
    Mass-weighted KL-based score      & 24.07 & 0.766 & 0.392 \\
    Random                                  & 22.70 & 0.725 & 0.438 \\
    Displacement in widths                  & 24.17 & 0.781 & 0.375 \\
    Center distance plus a scaled color term & 24.58 & 0.788 & 0.369 \\
    \tabgroup{4}{Stage I}
    Pruning alone ($\kappa = 1$)            & 21.85 & 0.765 & 0.386 \\
    Merging alone ($\kappa = 10$)           & 23.20 & 0.752 & 0.404 \\
    Merging alone, KL order (NanoGS)        & 22.61 & 0.749 & 0.408 \\
    Three rounds, $W_i$ recomputed          & 24.45 & 0.783 & 0.372 \\
    \tabgroup{4}{Stage II, operator}
    Mass-based opacity, clipped to one      & 17.53 & 0.657 & 0.473 \\
    Without the spread terms                & 24.12 & 0.778 & 0.366 \\
    SH of the heavier member                & 24.09 & 0.775 & 0.377 \\
    \tabgroup{4}{Stage II, schedule}
    $k = 8$                                 & 24.45 & 0.785 & 0.368 \\
    $k = 32$                                & 24.40 & 0.783 & 0.371 \\
    \bottomrule
  \end{tabular}
\end{table}

\clearpage
\section{Choosing target views}
\label{sec:targets}
\label{sec:supp:targets}

Because \method reads only camera poses, its target views can be any set of viewpoints, not only the training cameras.
This section tests that flexibility at $10\,\%$ retention with the handover fixed at $\kappa=3$, as in \cref{sec:targeted-main}.
Scoring Stage~I from one sector of the capture instead of all training cameras gains $1.2$\,dB inside the sector and $2.3$\,dB along a path through it, at a cost of $6.6$\,dB outside.

\paragraph{Sector protocol.}
Camera centers are projected onto the plane of their two principal directions, and one sector spans a quarter of the azimuth range, starting at the training camera of smallest azimuth.
The opposite quarter defines a second sector, and each scene averages the results of both.
Each sector contains $26$ to $77$ training cameras and $3$ to $11$ test cameras.
Stage~I uses only the sector's training cameras, and evaluation separates the held-out cameras inside and outside it, both scored against photographs.
The path inserts two poses between consecutive test cameras of the sector and is scored against renders of the full model, since these poses have no photographs.

\paragraph{Quality inside, outside and along the path.}
\Cref{tab:targets} gives the absolute metrics.
Sector targeting raises \method from $23.26$ to $24.46$\,dB inside the sector and from $25.38$ to $27.69$\,dB along the path, with paired intervals of $0.9$ to $1.5$ and $1.7$ to $2.9$\,dB, and it still gains $1.3$\,dB inside at $\rho=0.05$.
Inside the sector, the targeted reduction exceeds LightGaussian with the same sector cameras by $2.5$\,dB and the camera-agnostic NanoGS by $2.4$\,dB.
The cost appears outside the sector, where PSNR falls by $6.6$\,dB, with interval $5.0$ to $8.1$\,dB.
As \cref{lem:T} predicts, field that lies off every target ray can be removed without changing the target renders, so primitives seen only from outside are pruned first.
Targeting therefore makes explicit what the target cameras must cover.

\newpage
\begin{table}[!htb]
\centering
  \caption{\textbf{Reduction for a sector of the capture.} PSNR at $\rho = 0.1$ on the test cameras inside one sector of the capture, on those outside it, and on a path between the test cameras of the sector, mean over $13$ scenes and two sectors per scene ($12$ scenes for GHAP). The full model reaches $27.76$ inside and $27.82$\,dB outside.}
  \label{tab:targets}
  \footnotesize
  \setlength{\tabcolsep}{3pt}
  \begin{tabular}{@{}lccc@{}}
    \toprule
    Method & Inside$\uparrow$ & Outside$\uparrow$ & Path$\uparrow$ \\
    \midrule
    \tabgroup{4}{Target cameras: sector}
    LightGaussian~\cite{fan2024lightgaussian} & 22.00 & 15.18 & \third{23.84} \\
    PUP\,3D-GS~\cite{hanson2025pup}           & 15.75 & 11.60 & 16.45 \\
    \method, $\kappa=3$                          & \first{24.46} & 16.68 & \first{27.69} \\
    \tabgroup{4}{Target cameras: all training cameras}
    LightGaussian~\cite{fan2024lightgaussian} & 20.34 & \third{20.23} & 21.35 \\
    PUP\,3D-GS~\cite{hanson2025pup}           & 13.41 & 13.44 & 13.68 \\
    \method, $\kappa=3$                          & \second{23.26} & \first{23.23} & \second{25.38} \\
    \tabgroup{4}{No target cameras}
    GHAP~\cite{wang2025ghap}                  & 18.30 & 18.27 & 18.93 \\
    NanoGS~\cite{xiong2026nanogs}             & \third{22.07} & \second{22.05} & 23.58 \\
    \bottomrule
  \end{tabular}

\end{table}

\paragraph{Test poses as targets.}
Using the test-camera poses directly as targets raises test-view PSNR by $0.3$\,dB at $\rho=0.1$ and $0.5$\,dB at $\rho=0.05$, while lowering training-view PSNR by $1.2$ and $1.0$\,dB.
The reduction reads these poses but not the test photographs.
The gains are smaller than for sector targeting, consistent with the test poses of the standard split interleaving with the training poses, which already cover them.

\end{document}